\documentclass[10pt,letterpaper]{article}

\PassOptionsToPackage{numbers,compress}{natbib}

\makeatletter
\newif\if@anonymous\@anonymousfalse

\newcommand{\@neuripsordinal}{39th}
\newcommand{\@neuripsyear}{2025}
\newcommand{\@neuripslocation}{San Diego}

\usepackage{environ}
\newcommand{\acksection}{\section*{Acknowledgments and Disclosure of Funding}}
\NewEnviron{ack}{%
  \acksection
  \BODY
}

\RequirePackage{natbib}

\usepackage[verbose=true,letterpaper]{geometry}
\AtBeginDocument{
  \newgeometry{
    textheight=9in,
    textwidth=5.5in,
    top=1in,
    headheight=12pt,
    headsep=25pt,
    footskip=30pt
  }
  \@ifpackageloaded{fullpage}
    {\PackageWarning{neurips_2025}{fullpage package not allowed! Overwriting formatting.}}
    {}
}

\renewcommand{\normalsize}{%
  \@setfontsize\normalsize\@xpt\@xipt
  \abovedisplayskip      7\p@ \@plus 2\p@ \@minus 5\p@
  \abovedisplayshortskip \z@ \@plus 3\p@
  \belowdisplayskip      \abovedisplayskip
  \belowdisplayshortskip 4\p@ \@plus 3\p@ \@minus 3\p@
}
\normalsize
\renewcommand{\small}{%
  \@setfontsize\small\@ixpt\@xpt
  \abovedisplayskip      6\p@ \@plus 1.5\p@ \@minus 4\p@
  \abovedisplayshortskip \z@  \@plus 2\p@
  \belowdisplayskip      \abovedisplayskip
  \belowdisplayshortskip 3\p@ \@plus 2\p@   \@minus 2\p@
}
\renewcommand{\footnotesize}{\@setfontsize\footnotesize\@ixpt\@xpt}
\renewcommand{\scriptsize}{\@setfontsize\scriptsize\@viipt\@viiipt}
\renewcommand{\tiny}{\@setfontsize\tiny\@vipt\@viipt}
\renewcommand{\large}{\@setfontsize\large\@xiipt{14}}
\renewcommand{\Large}{\@setfontsize\Large\@xivpt{16}}
\renewcommand{\LARGE}{\@setfontsize\LARGE\@xviipt{20}}
\renewcommand{\huge}{\@setfontsize\huge\@xxpt{23}}
\renewcommand{\Huge}{\@setfontsize\Huge\@xxvpt{28}}

\providecommand{\section}{}
\renewcommand{\section}{%
  \@startsection{section}{1}{\z@}%
                {-2.0ex \@plus -0.5ex \@minus -0.2ex}%
                { 1.5ex \@plus  0.3ex \@minus  0.2ex}%
                {\large\bf\raggedright}%
}
\providecommand{\subsection}{}
\renewcommand{\subsection}{%
  \@startsection{subsection}{2}{\z@}%
                {-1.8ex \@plus -0.5ex \@minus -0.2ex}%
                { 0.8ex \@plus  0.2ex}%
                {\normalsize\bf\raggedright}%
}
\providecommand{\subsubsection}{}
\renewcommand{\subsubsection}{%
  \@startsection{subsubsection}{3}{\z@}%
                {-1.5ex \@plus -0.5ex \@minus -0.2ex}%
                { 0.5ex \@plus  0.2ex}%
                {\normalsize\bf\raggedright}%
}
\providecommand{\paragraph}{}
\renewcommand{\paragraph}{%
  \@startsection{paragraph}{4}{\z@}%
                {1.5ex \@plus 0.5ex \@minus 0.2ex}%
                {-1em}%
                {\normalsize\bf}%
}
\providecommand{\subparagraph}{}
\renewcommand{\subparagraph}{%
  \@startsection{subparagraph}{5}{\z@}%
                {1.5ex \@plus 0.5ex \@minus 0.2ex}%
                {-1em}%
                {\normalsize\bf}%
}

\newlength{\@neuripsabovecaptionskip}
\newlength{\@neuripsbelowcaptionskip}

\renewenvironment{table}
  {\setlength{\abovecaptionskip}{\@neuripsbelowcaptionskip}%
   \setlength{\belowcaptionskip}{\@neuripsabovecaptionskip}%
   \@float{table}}
  {\end@float}

\renewcommand{\footnoterule}{\kern-3\p@ \hrule width 12pc \kern 2.6\p@}
\def\@listi  {\leftmargin\leftmargini}
\def\@listii {\leftmargin\leftmarginii
              \labelwidth\leftmarginii
              \advance\labelwidth-\labelsep
              \topsep  2\p@ \@plus 1\p@    \@minus 0.5\p@
              \parsep  1\p@ \@plus 0.5\p@ \@minus 0.5\p@
              \itemsep \parsep}
\def\@listiii{\leftmargin\leftmarginiii
              \labelwidth\leftmarginiii
              \advance\labelwidth-\labelsep
              \topsep    1\p@ \@plus 0.5\p@ \@minus 0.5\p@
              \parsep    \z@
              \partopsep 0.5\p@ \@plus 0\p@ \@minus 0.5\p@
              \itemsep \topsep}
\def\@listiv {\leftmargin\leftmarginiv
              \labelwidth\leftmarginiv
              \advance\labelwidth-\labelsep}
\def\@listv  {\leftmargin\leftmarginv
              \labelwidth\leftmarginv
              \advance\labelwidth-\labelsep}
\def\@listvi {\leftmargin\leftmarginvi
              \labelwidth\leftmarginvi
              \advance\labelwidth-\labelsep}

\providecommand{\maketitle}{}
\renewcommand{\maketitle}{%
  \par
  \begingroup
    \renewcommand{\thefootnote}{\fnsymbol{footnote}}
    \renewcommand{\@makefnmark}{\hbox to \z@{$^{\@thefnmark}$\hss}}
    \long\def\@makefntext##1{%
      \parindent 1em\noindent
      \hbox to 1.8em{\hss $\m@th ^{\@thefnmark}$}##1
    }
    \thispagestyle{empty}
    \@maketitle
    \@thanks
    \@notice
  \endgroup
  \let\maketitle\relax
  \let\thanks\relax
}

\newcommand{\@toptitlebar}{
  \hrule height 4\p@
  \vskip 0.25in
  \vskip -\parskip%
}
\newcommand{\@bottomtitlebar}{
  \vskip 0.29in
  \vskip -\parskip
  \hrule height 1\p@
  \vskip 0.09in%
}

\providecommand{\@maketitle}{}
\renewcommand{\@maketitle}{%
  \vbox{%
    \hsize\textwidth
    \linewidth\hsize
    \vskip 0.1in
    \@toptitlebar
    \centering
    {\LARGE\bf \@title\par}
    \@bottomtitlebar
    \if@anonymous
      \begin{tabular}[t]{c}\bf\rule{\z@}{24\p@}
        Anonymous Author(s) \\
        Affiliation \\
        Address \\
        \texttt{email} \\
      \end{tabular}%
    \else
      \def\And{%
        \end{tabular}\hfil\linebreak[0]\hfil%
        \begin{tabular}[t]{c}\bf\rule{\z@}{24\p@}\ignorespaces%
      }
      \def\AND{%
        \end{tabular}\hfil\linebreak[4]\hfil%
        \begin{tabular}[t]{c}\bf\rule{\z@}{24\p@}\ignorespaces%
      }
      \begin{tabular}[t]{c}\bf\rule{\z@}{24\p@}\@author\end{tabular}%
    \fi
    \vskip 0.3in \@minus 0.1in
  }
}

\newcommand{\ftype@noticebox}{8}
\newcommand{\@notice}{%
  \enlargethispage{2\baselineskip}%
  \@float{noticebox}[b]%
    \footnotesize\@noticestring%
  \end@float%
}

\renewenvironment{abstract}%
{%
  \vskip 0.075in%
  \centerline%
  {\large\bf Abstract}%
  \vspace{0.5ex}%
  \begin{quote}%
}
{
  \par%
  \end{quote}%
  \vskip 1ex%
}

\newcommand{\answerTODO}[1][]{\textcolor{red}{\bf [TODO]}}
\newcommand{\justificationTODO}[1][]{\textcolor{red}{\bf [TODO]}}

\newcommand{\@noticestring}{Preprint.}
\makeatother

\usepackage[utf8]{inputenc}
\usepackage[T1]{fontenc}
\usepackage[hidelinks]{hyperref}
\usepackage{url}
\usepackage{booktabs}
\usepackage{amsfonts}
\usepackage{amsmath}
\usepackage{amssymb}
\usepackage{nicefrac}
\usepackage{microtype}
\usepackage{xcolor}
\usepackage{graphicx}
\usepackage{bbm}
\usepackage{caption}
\usepackage{multirow}
\usepackage{array}
\usepackage{wrapfig}
\usepackage{placeins}
\usepackage{float}

\title{AeroOcc: Geometry-Aware 4D Occupancy Generation\\ for Aerial World Modeling}

\author{
	\textbf{
		Jianqiang Xiao\quad
		Zhengyang Han\quad
		Xiang Deng} \\
	\textbf{
		Zhekai Zhang\quad
		Changfeng Sun\quad
		Liqiang Nie\thanks{Corresponding author}} \\
	Harbin Institute of Technology, Shenzhen \\
	\texttt{xiaojianqiang@hit.edu.cn}
}

\begin{document}

\raggedbottom
\maketitle

\begin{abstract}
Three-dimensional semantic occupancy provides a structured representation of scene geometry, free space, and unobserved regions, offering a promising foundation for unmanned aerial vehicle (UAV) motion planning. However, onboard sensors provide only partial observations, motivating generative models that learn the spatiotemporal distribution of aerial occupancy as a foundation for future predictive world models. Existing 4D occupancy generation methods target autonomous driving, whose planar motion and constrained viewpoints differ from aerial environments. To address this gap, we introduce AeroOcc, a benchmark and geometry-aware framework for unconditional aerial 4D semantic occupancy generation. AeroOcc contains 41,497 frames from 431 flight episodes across 11 simulated environments, represented as $64\times64\times32$ semantic occupancy grids with explicit free and unknown states. To address the limitations of fixed HexPlane feature fusion under spatially heterogeneous aerial observations, we propose Geometry-Adaptive Explicit Spatial Synthesis (GA-ESS), which adaptively modulates spatial plane features to improve semantic occupancy reconstruction. To enhance geometric interactions during latent diffusion, we introduce a 4D Geometric Anchor that explicitly establishes correspondence among factorized plane tokens through shared space-time coordinates. A complementary Vertical-Motion Bridge models self-predicted vertical displacement without external motion conditions. Extensive experiments demonstrate a 4.07-percentage-point improvement in masked semantic reconstruction mIoU (59.80\% to 63.87\%) and a 38.1\% reduction in generative FID (85.48 to 52.95) over a retrained baseline.
\end{abstract}

%
%
%
\section{Introduction}
\label{sec:intro}

Low-altitude unmanned aerial vehicles (UAVs) operate in cluttered three-dimensional environments, where buildings, vegetation, and terrain constrain navigable space and occlude onboard observations. 3D semantic occupancy represents such partially observed scenes by assigning \emph{occupied}, \emph{free}, and \emph{unknown} states~\cite{elfes} with semantic labels, and is central to occupancy benchmarks and prediction in autonomous driving~\cite{occ3d,tpvformer,surroundocc}. Yet a single occupancy map does not capture the spatial structure and temporal variation encountered in flight; learning the joint distribution of aerial semantic occupancy sequences could provide a foundation for future predictive world models~\cite{worldmodels,dreamerv3}.

Most existing 4D occupancy generation methods target autonomous driving, where motion is predominantly planar and observations are captured from road-level viewpoints~\cite{dynamiccity}; these characteristics do not transfer directly to aerial flight. An analysis of 431 UAV flight episodes across 11 simulated environments reveals two salient properties. First, vertical translation is common: 65.96\% of 16-frame windows exhibit a net vertical displacement of at least 1\,m, and approximately 20\% exceed 4\,m. Second, semantic occupancy varies strongly across height, its proportion differing by up to 6.5$\times$ among four height bands of the local voxel grid. Each sequence also reflects both the scene and the UAV's changing viewpoints, not a fully observed reconstruction. These properties motivate a dedicated aerial benchmark and geometry-aware generative models.

We therefore formulate \emph{unconditional aerial 4D occupancy generation}: given only noise, sample a 16-frame sequence of semantic occupancy grids, $\mathcal{O}_{1:T} \sim p_\theta(\mathcal{O}_{1:T})$ with $T{=}16$, from a generator that approximates the empirical distribution of aerial occupancy sequences in AeroOcc---no observed history, externally provided trajectory, or scene identity is provided at sampling time. Unlike conditional future prediction, which extrapolates from an observed history and a planned path, this task characterizes the distribution of aerial occupancy sequences itself; we measure its fidelity and coverage with FID~\cite{fid}, KID~\cite{kid}, and precision/recall in the feature space of an independent 3D autoencoder.

Recent 4D occupancy generators rely on compact latent representations. DynamicCity \cite{dynamiccity} factorizes each 16-frame volume into six learned planes (xy, xz, yz, tx, ty, tz) \cite{hexplane,kplanes} whose features are decoded into occupancy, and its latent diffusion transformer arranges plane rows as tokens (Padded Rollout Operation, PRO). \textbf{Challenge I.} Heterogeneous geometry in compact representation. The fixed Hadamard fusion combines the broadcast planes without spatially adaptive modulation of individual plane features. We address this with Geometry-Adaptive Explicit Spatial Synthesis (GA-ESS), a factored modulation in the VAE decoder: a lightweight router predicts spatial gating fields, shared along height, that rescale each spatial plane immediately before the existing Hadamard fusion. \textbf{Challenge II.} Implicit 4D correspondence in PRO-based denoising. Although PRO packs the six planes into a unified token representation, correspondence among tokens sharing the same 4D coordinate remains implicit in self-attention. We add a 4D geometric anchor interaction (+0.96M parameters) that groups, at selected transformer blocks, the six tokens of each shared coordinate, fuses them, and adds the result back as a residual, making this correspondence explicit. A complementary vertical-motion bridge lets the denoiser condition on its own prediction of per-frame vertical displacement---a motion component typically underrepresented in ground-driving data---without external input.

Our contributions are:
\begin{itemize}
\item \textbf{An aerial 4D occupancy benchmark.} We introduce AeroOcc, a benchmark for unconditional aerial 4D semantic occupancy generation, comprising 11 simulated environments and 431 UAV flight episodes. Its observation-grounded annotations distinguish free, unknown, and semantically occupied voxels, supporting a standardized 16-frame generation protocol.
\item \textbf{Geometry-Adaptive Explicit Spatial Synthesis (GA-ESS).} We introduce spatially adaptive modulation of the three spatial HexPlane features before their Hadamard fusion, enabling location-dependent feature modulation while preserving the original fusion operator and temporal planes.
\item \textbf{Geometry-aware latent denoising.} We enhance HexPlane diffusion with a 4D Geometric Anchor that explicitly coordinates interactions among plane tokens sharing space-time coordinates, and a Vertical-Motion Bridge that incorporates self-predicted vertical displacement without external motion conditioning.
\end{itemize}

\section{Related Work}
\label{sec:related}

\subsection{Aerial 3D Scene Understanding}
\label{sec:related_aerial}

Occupancy has served as the spatial backbone of robotic mapping since occupancy grids~\cite{elfes}: probabilistic volumetric maps maintain occupied, free, and unknown states over octrees~\cite{octomap}, and micro-aerial-vehicle stacks incrementally build signed-distance maps for local replanning~\cite{voxblox}---metric, continuously updated, but purely geometric records of what has been observed. Recent UAV systems add semantics to sparse mapping, e.g.\ S3M couples RGB-D semantic segmentation with sparse mapping aboard a UAV~\cite{s3m}, yet labels accrue only along flown trajectories. Semantic scene completion (SSC) extends occupancy from observation to inference, predicting labels for occluded and unobserved voxels from a current sensor input: SemanticKITTI formalized the task for ground LiDAR~\cite{semantickitti}, SfmOcc brings camera-based prediction to urban streets~\cite{sfmocc}, OccuFly~\cite{occuflight} benchmarks camera-based SSC from real aerial imagery with explicit occlusion masks, and SkyShield~\cite{skyshield} targets front-view monocular semantic occupancy for low-altitude flight. Orthogonally, UAV3D~\cite{uav3d} benchmarks 3D detection and tracking for UAVs. These lines differ in output but share one regime: they process data observed during operation, whether a current frame or an accumulated history. AeroOcc instead models the \emph{unconditional distribution} of UAV-observed 4D semantic occupancy sequences, which no observation-driven pipeline above estimates.

\subsection{Occupancy World Models}
\label{sec:related_generation}

One family of occupancy world models performs \emph{conditional forecasting}: given observed history, predict how occupancy evolves. OccWorld~\cite{occworld} forecasts future 3D occupancy with a GPT-style transformer over quantized tokens, conditioned on past occupancy and ego actions; Cam4DOcc~\cite{cam4docc} benchmarks camera-only 4D occupancy forecasting from observed image sequences; COME~\cite{come} conditions on scene-centric control commands that separate ego-motion from scene evolution; GAST~\cite{gast} strengthens geometry-aware spatio-temporal context modeling for such forecasting; and SparseWorld-TC~\cite{sparseworldtc} bypasses occupancy tokenization via end-to-end trajectory-conditioned prediction. Related lines include unsupervised LiDAR occupancy fields~\cite{uno,dio}, streaming Gaussian world models~\cite{gaussianworld}, semi-supervised pre-training~\cite{preworld}, and forecasting coupled with end-to-end planning~\cite{dow}. These models presume observed history and predict specific futures; our unconditional setting is complementary, characterizing the scene distribution such conditioning draws from.

Beyond conditional forecasting, generative approaches model occupancy distributions. SemCity~\cite{semcity} generates static outdoor semantic scenes; OccSora~\cite{occsora} generates trajectory-conditioned 4D occupancy sequences; and GenieDrive~\cite{geniedrive} uses forecast occupancy to guide multi-view video generation. DynamicCity~\cite{dynamiccity}, our primary technical baseline, builds on factorized representations~\cite{hexplane,kplanes,eg3d}, encoding 4D occupancy into six planes and generating their latents through PRO-packed diffusion. Its decoder already performs cross-plane Hadamard fusion; our extensions instead introduce spatially adaptive plane modulation and explicit coordinate-based interactions during denoising (Secs.~\ref{sec:gaess} and~\ref{sec:anchor}). Separately, an aerial world-modeling approach generates future observations conditioned on past frames and actions~\cite{anwm}. To our knowledge, unconditional aerial 4D semantic occupancy generation has not been specifically benchmarked.

\section{The AeroOcc Benchmark}
\label{sec:dataset}


\begin{figure}[t]
    \centering
    \includegraphics[width=\textwidth]
        {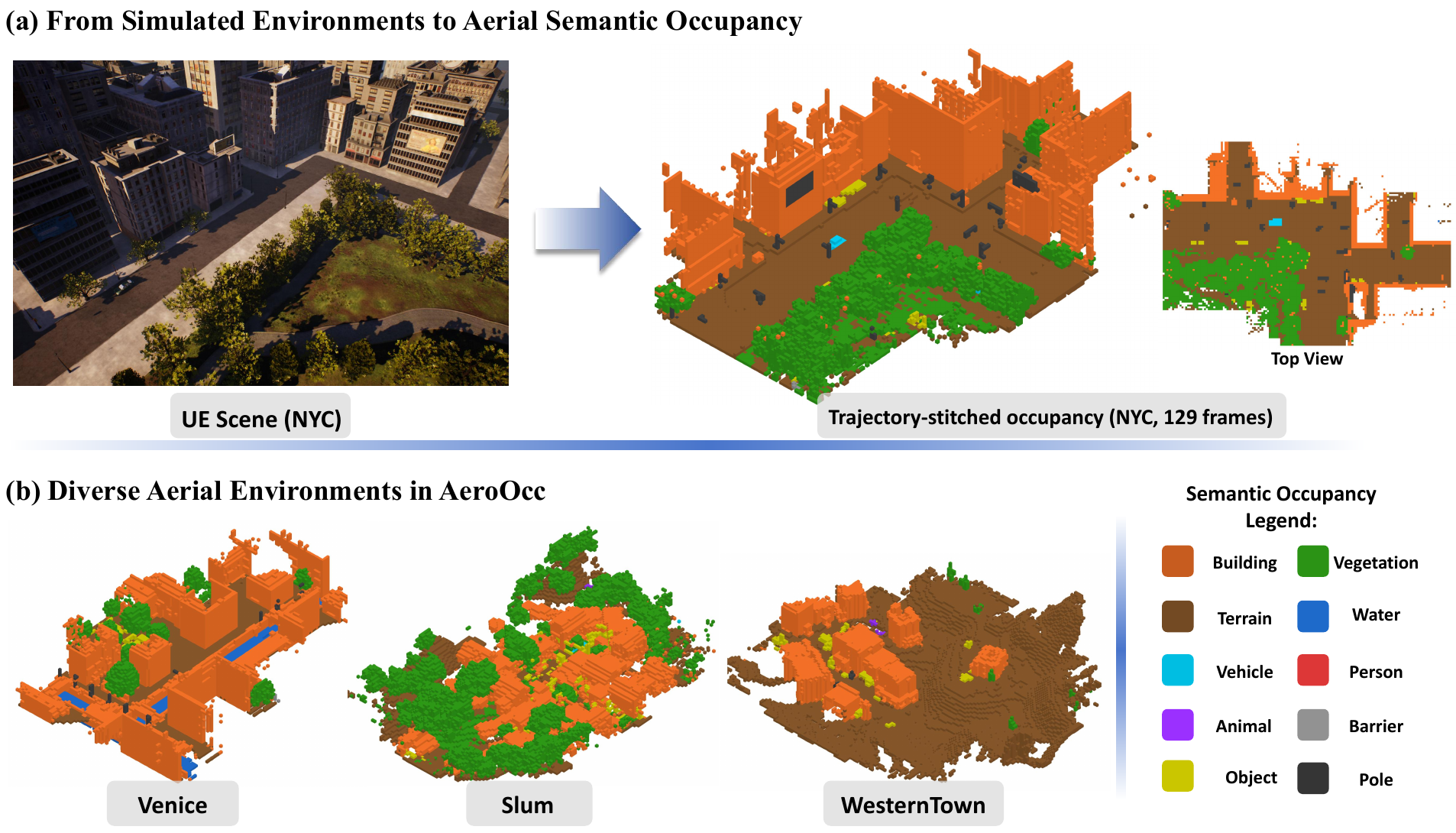}
    \caption{Overview of the AeroOcc benchmark. (a) Semantic occupancy aggregated from multi-view observations along UAV trajectories, in 3D and top-down views. (b) Diverse environments with ten semantic classes; only occupied voxels are shown.}
    \label{fig:teaser}
\end{figure}

\begin{figure}[t]
    \centering
    \includegraphics[width=1.00\textwidth]
        {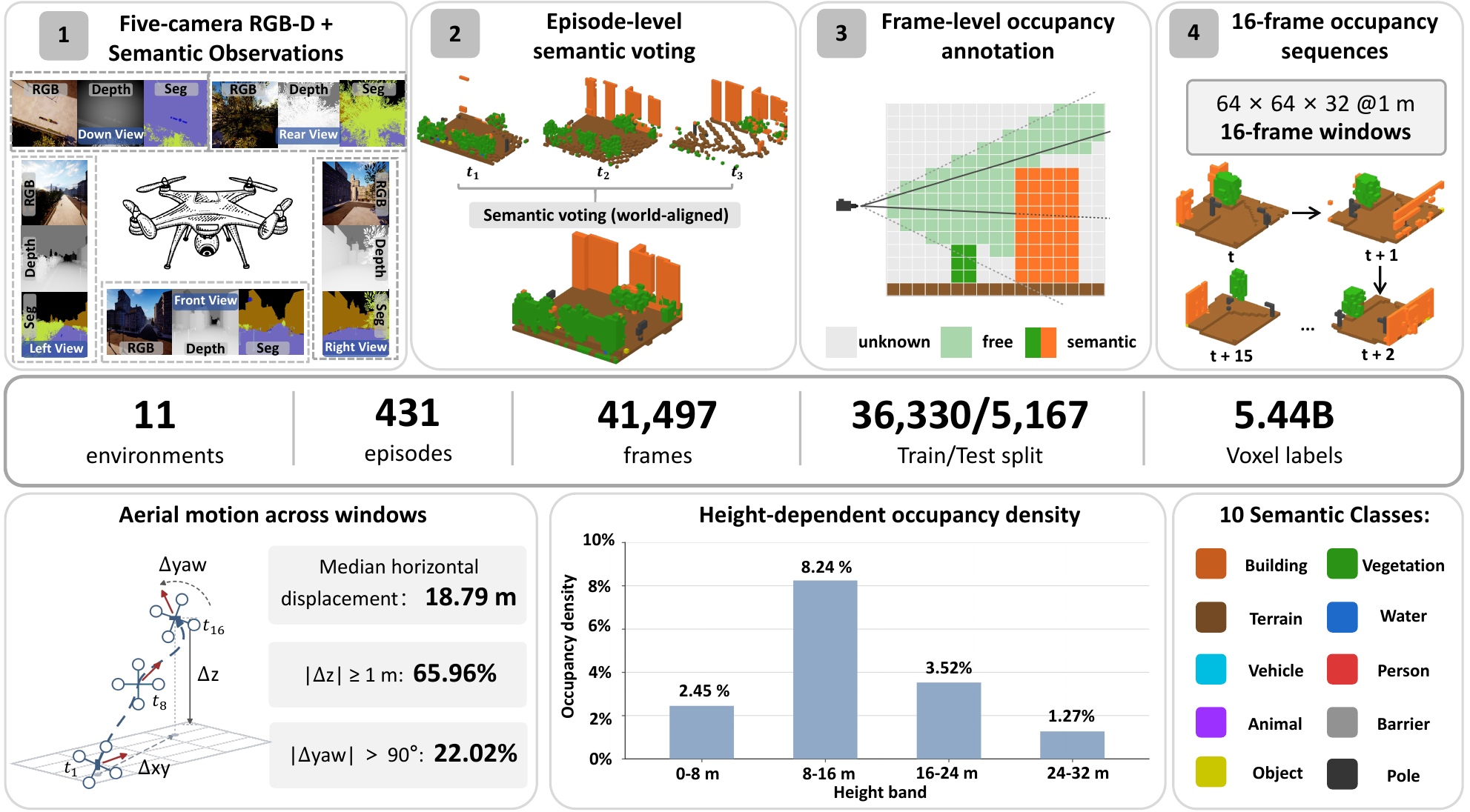}
    \caption{AeroOcc benchmark construction and statistics. (1) Five-camera RGB-D and semantic observations collected along UAV flights. (2) Episode-level semantic voting into a world-aligned map. (3) Frame-level annotation of observed surfaces with visibility-based free/unknown splitting. (4) 16-frame sequences of $64\times64\times32$ occupancy grids. Bottom panels: dataset scale, aerial motion, height-dependent occupancy, and semantic classes.}
    \label{fig:benchmark}
\end{figure}

Fig.~\ref{fig:teaser} illustrates the benchmark, and Fig.~\ref{fig:benchmark} summarizes its construction pipeline.


\subsection{Data Collection}
\label{sec:data_collection}

All trajectories are collected in the UAV-ON simulation environments~\cite{uavon2025}, a photorealistic Unreal Engine testbed.
An object-goal navigation agent~\cite{beliefnav} with a discrete waypoint interface is flown to collect 431 successful flight episodes over 11 simulated environments. The data are the simulator's multi-camera sensor observations along these trajectories, not a top-down export of the simulator state.

The dataset, annotation pipeline, evaluation protocol, and baselines will be released; any controller can be paired with the released pipeline.

\subsection{Occupancy Annotation}
\label{sec:annotation}

Frames are labeled offline from the simulator's multi-camera depth and semantic renderings in two stages. \emph{Stage~1} back-projects the depth pixels, deposits their semantic labels as votes into one world-aligned grid shared across the episode, and assigns each frame's occupied voxels from that frame's own back-projected surface points, whose classes are the episode-level majority vote refined by protected filtering---a \emph{non-causal} fusion of semantic evidence across viewpoints. \emph{Stage~2} separates free from unknown per frame under the current pose: a voxel is \emph{free} if some camera sees an unobstructed path to it, with semantic voxels acting as occluders; unobserved voxels remain \emph{unknown}, and semantic voxels are never modified. Occupied support is thus frame-causal while semantic classes are episode-level aggregates, and free marks visibility, not guaranteed emptiness: the labels are densified offline ground truth, not a god-view reconstruction. The benchmark provides three-state occupancy annotations, verified over all 41{,}497 frames, in which free and unknown are separable per frame---the property every masked metric relies on (collection constants, rig constants, and per-stage rules in Supp.~A).

Each frame is annotated as a $64\times64\times32$ ego grid at 1\,m resolution with a three-state label space: \emph{free} (44.28\%), \emph{unknown} (51.84\%), and 10 \emph{semantic} classes (3.87\%), totaling 5.44B voxel-level labels. The median per-frame semantic shell covers only 3.86\% of the grid, making partial observability a measurable, voxel-countable property of every sample.

\subsection{Statistics and Quality Control}
\label{sec:dataset_stats}
Dataset statistics and trajectory-diversity quantiles are summarized in Fig.~\ref{fig:benchmark}.

\paragraph{Splits.}
The 372/59 train/test split is \emph{episode-disjoint but not scene-disjoint}: all 11 environments contribute flight episodes to both splits, and no episode is shared. Evaluation therefore measures generalization to unseen flight routes over \emph{seen} scenes---not to unseen environments; a scene-disjoint protocol remains future work.

Motion is waypoint-quantized, all flight is pure yaw (roll and pitch exactly zero), and per-scene motion profiles differ by up to $5\times$.

\paragraph{Implications for aerial 4D generation.}
Height-band heterogeneity motivates geometry-adaptive plane fusion (GA-ESS, Sec.~\ref{sec:gaess}); pervasive vertical motion and viewpoint change motivate the 4D anchor's explicit space-time alignment and a vertical-motion bridge in the denoiser (Sec.~\ref{sec:anchor}). Both links are design motivations from measured statistics, not causal demonstrations; Sec.~\ref{sec:experiments} evaluates each module in isolation.


\section{Geometry-Aware 4D Occupancy Generation}
\label{sec:method}

\subsection{Overview and Task Formulation}
\label{sec:method_overview}

\begin{wrapfigure}{r}{0.50\textwidth}
    \vspace{-1.0em}
    \centering
    \includegraphics[width=\linewidth]{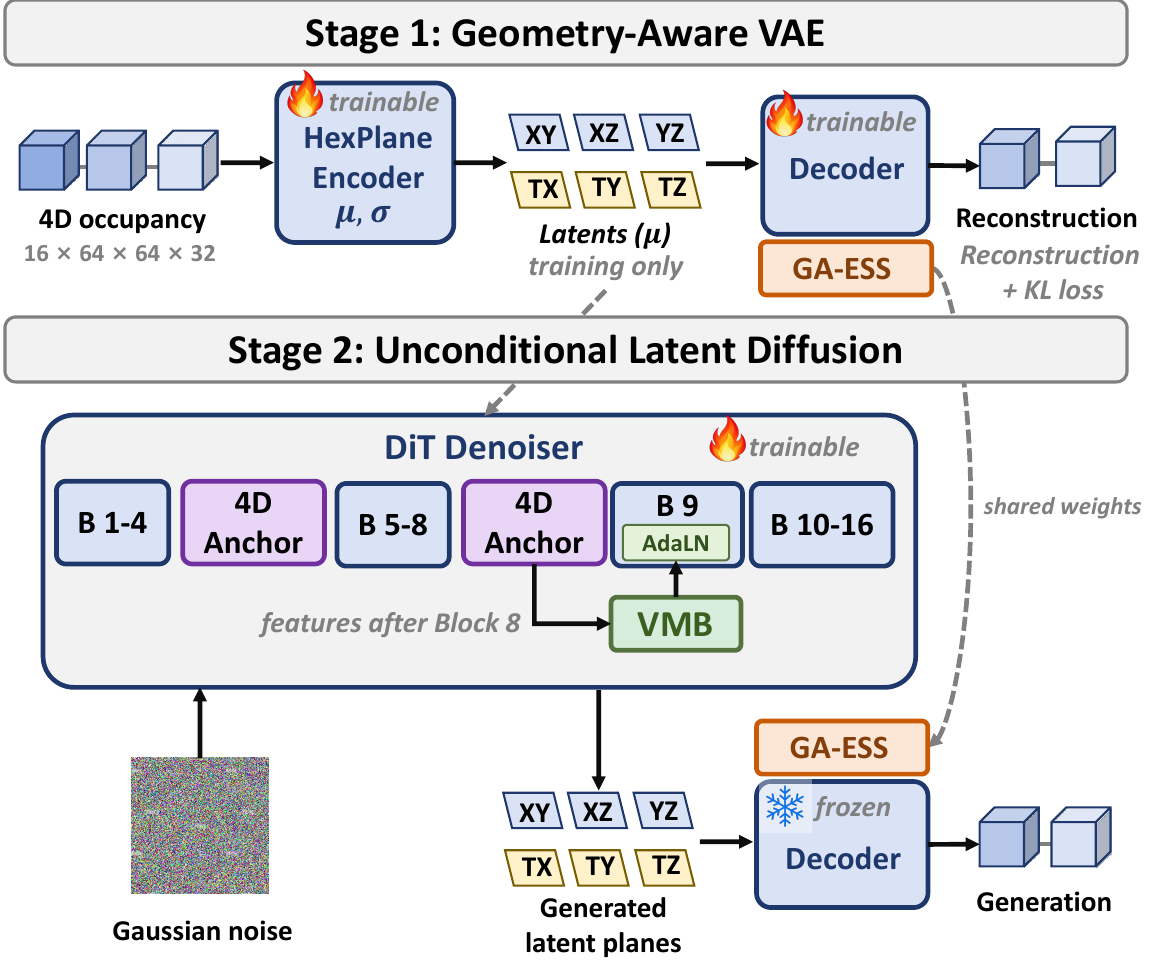}
    \caption{Overview of the AeroOcc framework. \textbf{Stage 1:} a geometry-aware VAE encodes 4D occupancy into six HexPlane latents and reconstructs it with the GA-ESS decoder. \textbf{Stage 2:} an unconditional latent diffusion DiT, with 4D Geometric Anchors after blocks 4 and 8 and a VMB modulating block~9 through AdaLN, generates latents that a frozen decoder with shared Stage-1 weights maps back to occupancy.}
    \label{fig:method}
    \vspace{-0.8em}
\end{wrapfigure}

A training sample is a 16-frame sequence $\mathbf{O}$ of $64{\times}64{\times}32$ ego-grid semantic occupancy: label $0$ denotes \emph{free} space and labels $1$--$10$ the ten semantic classes of Sec.~\ref{sec:annotation}. \emph{Unknown} is a benchmark annotation state, not a predicted class---the decoder outputs 11-way logits over free and the ten classes, and a validity mask excludes unknown voxels from the reconstruction loss and metrics (masked protocol)---whereas the mask $\mathcal{M}$ in Eq.~\eqref{eq:ddpm} excludes padded PRO tokens from the diffusion loss. The main task is \emph{unconditional} 4D occupancy generation: we model $p(\mathbf{O})$ and sample complete sequences from noise without conditioning on observed history, external trajectories, or elevation inputs.

Fig.~\ref{fig:method} shows the two-stage design. Stage~1 trains a HexPlane-style VAE~\cite{vae} that compresses each sequence into six factorized planes---three spatial, $\{xy,xz,yz\}$, and three temporal, $\{tx,ty,tz\}$---and decodes voxel logits by upsampling and fusing their broadcast volumes; GA-ESS (Sec.~\ref{sec:gaess}) reweights the spatial planes in this decoder. The six latent planes are the state Stage~2 models: a DiT~\cite{dit,ldm} denoises them jointly, interleaved with the 4D Geometric Anchor (Sec.~\ref{sec:anchor}), which exchanges information across planes at every denoising step, and a vertical-motion bridge (Sec.~\ref{sec:anchor}) conditioning on a self-inferred vertical-displacement estimate. Writing $\mathbf{z}$ for the packed latents, the DiT minimizes the masked $\epsilon$-prediction objective~\cite{ddpm}
\begin{equation}
\begin{split}
  \mathcal{L}_{\mathrm{diff}}
  &\;=\; \mathbb{E}_{\mathbf{z},\,\epsilon\sim\mathcal{N}(0,I),\,t}\,
  \big\| \epsilon - \epsilon_\theta(\mathbf{z}_t, t) \big\|^2_{\mathcal{M}},\\
  \mathbf{z}_t &= \sqrt{\bar\alpha_t}\,\mathbf{z}
  + \sqrt{1-\bar\alpha_t}\,\epsilon,
\end{split}
  \label{eq:ddpm}
\end{equation}
where $\bar\alpha_t$ follows a linear $1000$-step schedule and $\|\cdot\|^2_{\mathcal{M}}$ restricts the loss to valid (non-padded) tokens. Equation~(1) is the masked noise-prediction component; the full training objective $\mathcal{L}_{\mathrm{diff}}$ additionally includes the learned-range variational term for the model-predicted variance, computed over the packed grid without this mask (Supp.~B.6). Sampling starts from pure noise and runs the full ancestral chain with EMA weights; the frozen GA-ESS decoder then maps the denoised planes back to a 16-frame sequence.

\subsection{HexPlane VAE with GA-ESS}
\label{sec:gaess}


\paragraph{Base VAE.}
We build on the DynamicCity VAE~\cite{dynamiccity}. Voxel labels are embedded and processed by two 3D-CNN stems (spatial and temporal); per-plane projection transformers pool over the two complement axes of each plane, and a per-plane linear head parameterizes $q_\phi(\mathbf{z}\,|\,\mathbf{O})=\prod_{p}\mathcal{N}(\boldsymbol\mu_p, \mathrm{diag}\,\boldsymbol\sigma_p^{2})$. Training minimizes class-weighted cross-entropy and Lov\'asz losses on the $11$-way voxel logits plus $0.0015\,\mathcal{D}_{\mathrm{KL}}$, with unknown voxels masked. The decoder upsamples the planes, broadcasts each over its complement axes, fuses the six volumes by Hadamard product, and a 3D-CNN head predicts per-voxel logits at $64\times64\times32$.

\paragraph{Factored geometry-adaptive modulation.}
The Hadamard fusion applies one fixed product everywhere and offers no explicit mechanism to adapt the contribution of each spatial plane to location-dependent scene structure. GA-ESS (Fig.~\ref{fig:vae_module}a) inserts a factored reweighting immediately before the fusion; the temporal planes and the fusion operator itself are untouched. Let $\tilde{F}_p\in\mathbb{R}^{C\times h_p\times w_p}$, $C{=}64$, denote the three upsampled spatial plane features. Each is average-pooled and lifted onto a coarse $8{\times}8{\times}1$ grid shared across height, and a point-wise router $h_\rho$---stacked $1{\times}1{\times}1$ convolutions with $16$ hidden channels, hence no spatial receptive field---predicts logits $r\in\mathbb{R}^{3\times8\times8\times1}$. The gate field of plane $p$ at fusion location $v$ is
\begin{equation}
  g_p(v) \;=\; 1 + \alpha_p\,\tanh\!\big(\hat{r}_p(v)\big),
  \qquad
  \alpha_p \;=\; 0.8\,\tanh(\beta_p),
  \label{eq:gate}
\end{equation}
where $\hat{r}_p$ is $r_p$ trilinearly interpolated to the $32\times32\times16$ fusion resolution, and $\beta_p$ is zero-initialized, so $g_p\equiv 1$ at the start of training and $g_p\in(0.2,\,1.8)$ throughout. Writing $V_p$ for the broadcast volume of plane $p$, the fused volume becomes
\begin{equation}
\begin{split}
  V \;&=\;
  \big(g_{xy}\!\odot\!V_{xy}\big)\odot\big(g_{xz}\!\odot\!V_{xz}\big)\\
  &\quad\odot
  \big(g_{yz}\!\odot\!V_{yz}\big)\odot V_{tx}\odot V_{ty}\odot V_{tz},
\end{split}
  \label{eq:fuse}
\end{equation}
with each $g_p$ broadcast over time and channels. Because the router is point-wise and the gates act multiplicatively on features that are then combined by a fixed Hadamard product, GA-ESS introduces spatially adaptive feature modulation rather than simply widening the latent representation, adding $3{,}142$ parameters ($+0.19\%$ over the baseline VAE). We deliberately keep the modulation \emph{factored} (per-plane gates, no cross-plane routing), leaving explicit cross-plane coordination to the denoiser stage below.

\subsection{Latent Diffusion with the 4D Geometric Anchor}
\label{sec:anchor}

\paragraph{Base DiT.}
The DiT~\cite{dynamiccity} packs the six latents by PRO into a single $56\times56$ image $\mathbf{z}$ whose rows and columns interleave the temporal and spatial axes of the latent grid ($\bar{T}{=}8$, $\bar{X}{=}\bar{Y}{=}32$, $\bar{Z}{=}16$). A stride-$2$ patchifier maps it to $784$ tokens of dimension $384$, of which the $672$ inside real plane blocks are kept; padded tokens are excluded by the mask $\mathcal{M}$ in Eq.~\eqref{eq:ddpm}. A $16$-block DiT with adaLN-Zero timestep conditioning denoises the tokens. Because packing is row-per-plane, tokens describing the \emph{same} space-time coordinate sit in different rows, and their consistency is left to attention implicitly.

\begin{wrapfigure}{r}{0.50\textwidth}
  \vspace{-1.0em}
  \centering
  \includegraphics[width=\linewidth]{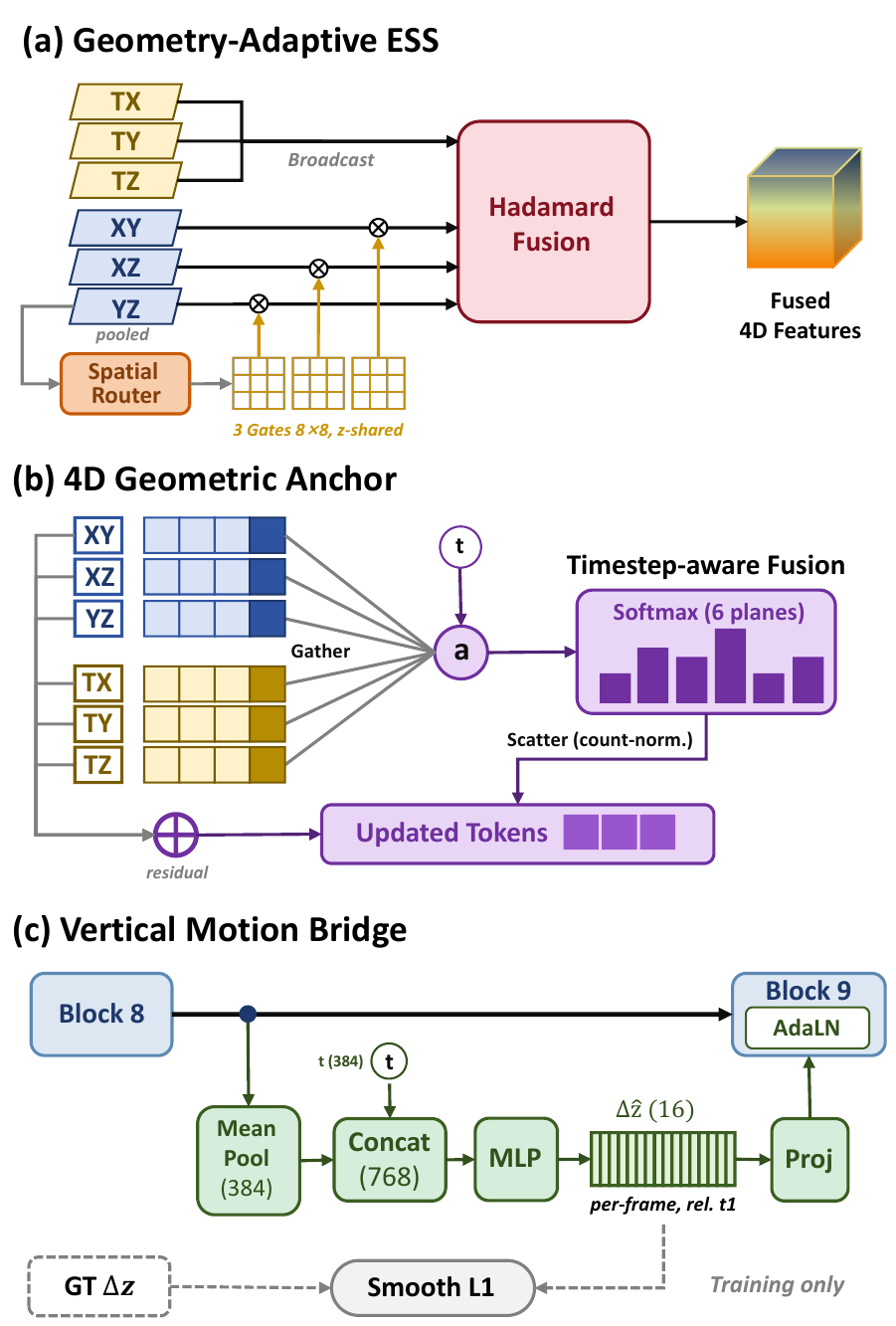}
\caption{Geometry-aware modules. (a)~\emph{GA-ESS}: per-plane gates rescale the spatial broadcast volumes before Hadamard fusion; temporal planes are unchanged. (b)~\emph{4D Geometric Anchor}: tokens sharing a space-time coordinate are gathered, fused, and scattered back as a residual. (c)~\emph{VMB}: self-predicts per-frame vertical displacement $\hat{dz}$, supervised only by an auxiliary loss, and modulates block~9's adaLN.}
  \label{fig:vae_module}
  \vspace{-0.8em}
\end{wrapfigure}

\paragraph{4D Geometric Anchor.}
The anchor (Fig.~\ref{fig:vae_module}b) makes this correspondence explicit inside the denoiser. The stride-$2$ patching halves each latent axis once more and thereby defines a set $\mathcal{A}$ of $4{\times}16{\times}16{\times}8{=}8192$ space-time anchors $\mathbf{a}=(t,x,y,z)$; every anchor identifies exactly one token per plane, $\tau_k(\mathbf{a})$---the token of plane $k$ that covers coordinate $\mathbf{a}$, from a static index table built once from the PRO layout. After transformer blocks $4$ and $8$, an anchor instance updates all tokens as follows. Tokens are first projected into a $96$-dimensional anchor space by per-plane maps $W^{\mathrm{in}}_k\in\mathbb{R}^{96\times384}$, giving $q_{\mathbf{a},k}=W^{\mathrm{in}}_k\,x_{\tau_k(\mathbf{a})}$. The six projections at each anchor are then fused with weights that depend on the current diffusion step through the timestep embedding $e_t\in\mathbb{R}^{384}$:
\begin{equation}
\begin{split}
  \alpha_{\mathbf{a},k}
  &\;=\;
  \frac{\exp\!\big(\langle q_{\mathbf{a},k},\,W_t e_t\rangle/\sqrt{d}
        + b_k\big)}
       {\sum_{j}\exp\!\big(\langle q_{\mathbf{a},j},\,W_t e_t\rangle/\sqrt{d}
        + b_j\big)},\\
  f_{\mathbf{a}} &\;=\; \sum_{k}\alpha_{\mathbf{a},k}\;q_{\mathbf{a},k},
\end{split}
  \label{eq:anchor_fuse}
\end{equation}
with $W_t\in\mathbb{R}^{96\times384}$, per-plane biases $b_k$, and $d{=}96$; the softmax runs over the six planes of a single anchor only. The fused feature is scattered back to tokens and applied as a residual,
\begin{equation}
  m_i \;=\; \frac{1}{c_i}\!\!\sum_{\mathbf{a}:\,\tau_{p(i)}(\mathbf{a})=i}
  \!\!f_{\mathbf{a}},
  \qquad
  x_i \;\leftarrow\; x_i + W^{\mathrm{out}}_{p(i)}\,m_i,
  \label{eq:anchor_back}
\end{equation}
where $p(i)$ is the plane of token $i$ and $c_i$ its constant anchor count ($32/64/64/128/128/256$ for $xy/xz/yz/tx/ty/tz$), so that a constant feature back-projects to itself; the output maps $W^{\mathrm{out}}_k\in\mathbb{R}^{384\times96}$ are zero-initialized, making the module an exact identity at the start of training. Two independent instances (after blocks $4$ and $8$) add $958{,}476$ parameters. Because every anchor groups precisely the six tokens sharing its $(t,x,y,z)$ coordinate, the mechanism is an explicit geometric correspondence rather than learned positional structure; unlike the VAE decoder's one-shot Hadamard fusion, it repeats this interaction at \emph{every} denoising step, with fusion weights conditioned on the diffusion timestep.

\paragraph{Vertical-motion bridge.}
The vertical-motion bridge (VMB; Fig.~\ref{fig:vae_module}c) targets a motion component typically underrepresented in ground-driving data. A lightweight head reads the pooled post-anchor token feature after block~8 with the timestep embedding and predicts the window's per-frame vertical displacement relative to the first frame, $\hat{dz}$. Ground-truth $dz$ enters training only through a SmoothL1 auxiliary loss $\mathcal{L}_{\mathrm{VMB}}$ (weight $\lambda$) and never as a conditioning input, giving the total objective $\mathcal{L}_{\mathrm{total}} = \mathcal{L}_{\mathrm{diff}} + \lambda\,\mathcal{L}_{\mathrm{VMB}}$; instead, the self-inferred $\hat{dz}$ is projected---from zero initialization---into the adaLN condition of block~9 as a global, token-shared modulation. At sampling time $\hat{dz}$ is recomputed from the generated intermediate state at every denoising step, so no external input enters this path and the main model remains strictly unconditional at inference. With the anchor present we use $\lambda{=}0.01$; the bridge reaches its best sample quality at an early transition point of training rather than at the budget end.


%
\section{Experiments}
\label{sec:experiments}

\paragraph{Setup.}
We evaluate (i) reconstruction on held-out test episodes under the masked protocol (unknown voxels excluded from the reconstruction loss and metrics for every method), and (ii) unconditional generation under a frozen protocol: all 299 evaluation windows, three sampling seeds per row (the 240 windows with a complete prior history serve history-dependent analyses only), with FID, KID, precision, and recall computed on frame-level features of an independent frozen 3D autoencoder~\cite{dynamiccity}, masking generated samples to the ground-truth observed support for evaluation only. For the checkpoint-swept configurations (DynamicCity and our AeroOcc variants), we report the checkpoint with the lowest FID on the evaluation windows. DOME is retrained on AeroOcc and evaluated at its fixed final checkpoint without FID-based selection, using the same three sampling seeds. Since checkpoint selection for the swept configurations uses the evaluation windows themselves, their reported generation metrics are not fully independent test estimates. Training seeds are fixed across variants; uncertainty is estimated by a paired window-block bootstrap (Supp.~C.5).


\begin{table}[t]
    \centering
    \small
    \setlength{\tabcolsep}{3.5pt}
    \begin{tabular}{@{}lccc@{}}
        \toprule
        Method & Params & mIoU (\%)$\uparrow$ & Occ IoU (\%)$\uparrow$ \\
        \midrule
        OccWorld~\cite{occworld}
            & 14.17M & 21.02 & 57.48 \\
        DOME~\cite{dome}
            & 97.84M & 9.99 & 36.30 \\
        DynamicCity~\cite{dynamiccity}
            & 1.66M & \underline{59.80} & \underline{68.54} \\
        \midrule
        \textbf{GA-ESS (ours)}
            & 1.66M (+3.1K) & \textbf{63.87} & \textbf{70.27} \\
        \bottomrule
    \end{tabular}
    \caption{\textbf{VAE reconstruction on AeroOcc.} Held-out test episodes, masked protocol (unknown voxels excluded from loss and scoring); mIoU averages the ten semantic classes. Occ IoU is the occupied-class IoU after binarizing semantic labels, pooled over observed voxels, not occupied-only semantic mIoU. All rows share voxel-weighted statistics over stride-1 windows: per-frame baselines are inferred once per frame and weighted by window coverage. All models retrained on AeroOcc; DynamicCity and GA-ESS share the training budget and checkpoint selection.}
    \label{tab:vae}
\end{table}

\begin{figure}[t]
  \centering
  \includegraphics[width=\textwidth]{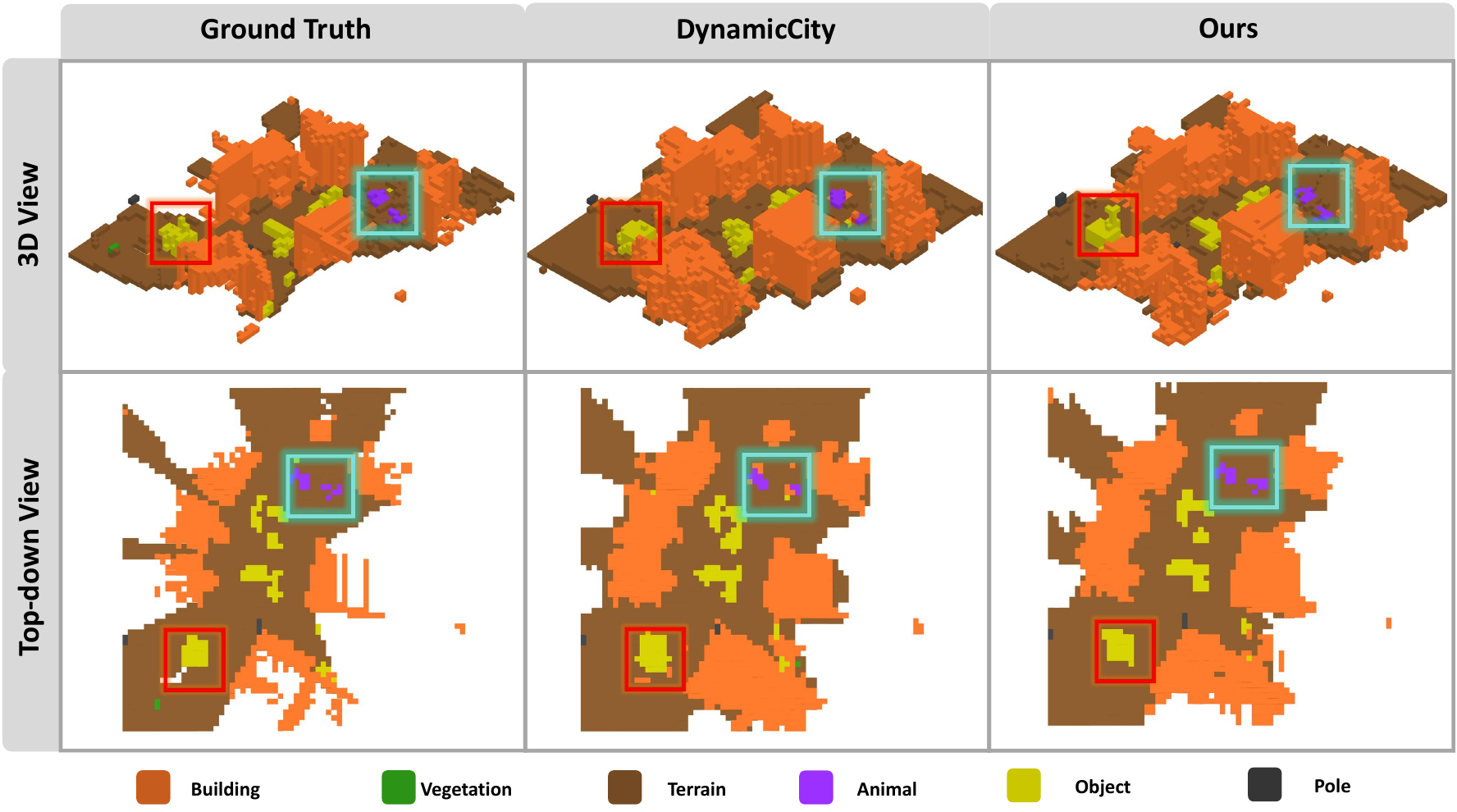}
\caption{Qualitative reconstruction on a held-out test window: ground truth, DynamicCity (retrained), and GA-ESS (ours) under identical camera, cropping, and colormap, as 3D and top-down views with insets zooming the same region. Aggregate quantitative results are reported in Table~\ref{tab:vae}.}
  \label{fig:vae_reconstruction}
\end{figure}


\begin{table}[t]
    \centering
    \footnotesize
    \setlength{\tabcolsep}{2pt}
    \renewcommand{\arraystretch}{1.08}
    \begin{tabular}{@{}llcccc@{}}
        \toprule
        VAE & DiT & FID$\downarrow$ & KID$\downarrow$
            & Prec$\uparrow$ & Rec$\uparrow$ \\
        \midrule
        DynamicCity~\cite{dynamiccity}
            & PRO & 85.48 & 360.33 & 0.1373 & 0.2739 \\
        DOME~\cite{dome}
            & DiT & 148.86 & 582.13 & 0.1389 & 0.0769 \\
        \midrule
        GA-ESS & PRO
            & 73.78 & 307.67 & \textbf{0.1460} & 0.2476 \\
        GA-ESS & +Anchor
            & 71.13 & 289.75 & 0.1448 & 0.2752 \\
        GA-ESS & +VMB
            & 78.00 & 344.98 & 0.1361 & \textbf{0.3245} \\
        \midrule
        GA-ESS & \textbf{+Anchor+VMB}
            & \textbf{52.95} & \textbf{174.99}
            & 0.1389 & 0.2155 \\
        \bottomrule
    \end{tabular}
    \caption{Unconditional 4D occupancy generation. 299 evaluation windows, three sampling seeds per row; checkpoints selected by FID for DynamicCity and our AeroOcc variants, DOME at its fixed final retrained checkpoint. DOME's 10-frame outputs are padded to 16 frames. +VMB enables the bridge alone (no anchor) and is an independent ablation, not an incremental row.}
    \label{tab:generation}
\end{table}

\begin{figure}[t]
    \centering
    \includegraphics[width=1.00\textwidth]
        {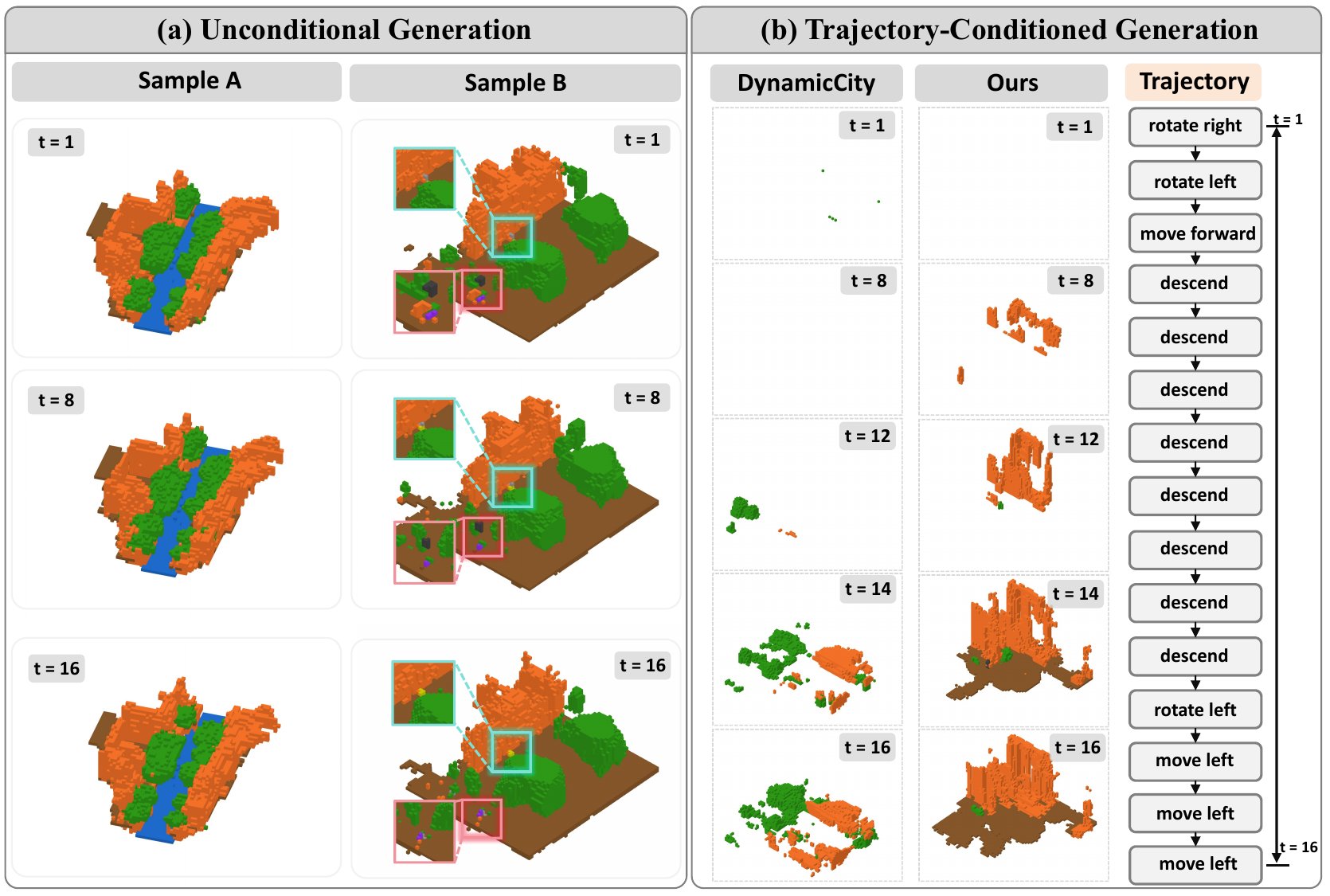}

\caption{Unconditional and trajectory-conditioned generation. (a) Two 16-frame sequences from the main AeroOcc model. (b) Independently fine-tuned DynamicCity and AeroOcc variants (70 epochs) generate from the same held-out trajectory and noise seed, without history observations; the trajectory condition includes per-frame planar displacement, heading, and vertical displacement $(\Delta x,\Delta y,\mathrm{yaw},\Delta z)$; the rightmost panel shows the recorded flight. Table~\ref{tab:generation} evaluates only unconditional models.}

    \label{fig:unconditional_generation}
\end{figure}

\paragraph{VAE reconstruction.}
Table~\ref{tab:vae} tests whether the driving-derived representation transfers to the aerial three-state contract. Retrained on AeroOcc identically, occupancy autoencoders from that line degrade under the masked protocol (OccWorld's tokenizer: 21.02; DOME's Occ-VAE: 9.99), a genuine transfer gap. Geometry-adaptive fusion closes part of it: at the same 100-epoch budget, GA-ESS lifts masked mIoU from 59.80 to 63.87 ($+$4.07; binary occupancy IoU from 68.54 to 70.27). Additional capacity and routing-design ablations, including a channel-capacity oracle at the same 30-epoch budget, are provided in Supp.~D.1. A paired qualitative comparison is shown in Fig.~\ref{fig:vae_reconstruction}.

\paragraph{Unconditional generation.}
Table~\ref{tab:generation} compares generation quality and isolates each module's contribution. DOME~\cite{dome}, retrained on AeroOcc, evaluated at its fixed final checkpoint in unconditional mode, and padded to 16 frames by replicating its final frame (our protocol adaptation; DOME natively generates 10 frames), reaches FID 148.86, far from DynamicCity retrained (85.48) and ours. Swapping only the VAE (DynamicCity vs.\ GA-ESS+PRO) reduces FID from 85.48 to 73.78, isolating GA-ESS at generation time; adding the 4D anchor (GA-ESS+PRO vs.\ GA-ESS+Anchor) reduces FID to 71.13 and KID to 289.75, raising recall (0.2476$\to$0.2752) at a marginal precision cost; the anchor improvement is not statistically significant under a paired window-block bootstrap (95\% CI includes zero). Adding the bridge (GA-ESS+Anchor vs.\ GA-ESS+Anchor+VMB) reaches FID 52.95 and KID 174.99 at the 80k transition point, while precision and recall decrease (0.1448/0.2752$\to$0.1389/0.2155): a fidelity--coverage trade; beyond 80k steps sample FID degrades despite falling training loss, suggesting a possible mismatch between the diffusion objective and sampling with the self-predicted motion bridge (Supp.~D.4). The bridge \emph{alone} reaches the highest recall (0.3245) at the cost of fidelity (FID 78.00). Fig.~\ref{fig:unconditional_generation} presents unconditional and trajectory-conditioned generation examples.

\section{Limitations and Conclusion}
\label{sec:conclusion}

\noindent\textbf{Limitations.} The train/test split is episode-disjoint but not scene-disjoint, so evaluation covers unseen flight routes in seen environments rather than unseen scenes. The dataset contains only successful simulated flights, with waypoint-quantized motion and no timestamps. Moreover, 51.84\% of voxels are unknown, limiting reconstruction evaluation to observed regions.

\noindent\textbf{Conclusion.} We introduced AeroOcc, a benchmark for unconditional aerial 4D semantic occupancy generation, together with a geometry-aware two-stage generator. GA-ESS raises masked mIoU from 59.80 to 63.87 via spatially adaptive plane modulation, and the full model with the 4D anchor and vertical-motion bridge reduces FID from 85.48 to 52.95. Despite a marginal isolated anchor gain and lower precision and recall than anchor-only, these results support geometry-aware generation for aerial scenes.

\FloatBarrier

{
    \small
    \bibliographystyle{plainnat}
    \bibliography{main}
}


\newpage
\appendix
\phantomsection
\addcontentsline{toc}{section}{Supplementary Material}

\begin{center}
  {\LARGE\bfseries Supplementary Material}
\end{center}
\vspace{0.4em}

This supplementary material provides additional details supporting the main paper: dataset and annotation statistics (Supp.~A), implementation details of GA-ESS and the 4D geometric anchor (Supp.~B), the evaluation protocol, including window construction, seeding, and geometry-aligned copy-paste baselines (Supp.~C), and additional quantitative results and qualitative conditional demonstrations (Supp.~D). All quantitative results follow the evaluation protocols detailed in the corresponding sections. The conditional demonstrations of Supp.~D are lightweight fine-tunes of the main unconditional model, shown for qualitative reference only.

\section{Dataset Details}
\label{supp:dataset}

\subsection{Environments, Episodes, and Scale}
\label{supp:dataset_scale}

All trajectories are collected in the UAV-ON simulation environments~\cite{uavon2025} with a discrete-waypoint navigation agent built on dual-layer belief mapping~\cite{beliefnav} (5\,m horizontal, $\pm$2\,m vertical, $15^\circ$ yaw increments). Table~\ref{tab:suppA_scale} summarizes the AeroOcc benchmark; all counts cover the complete dataset.

The 11 environments are: \emph{Barnyard}, \emph{BrushifyUrban}, \emph{CabinLake}, \emph{CityStreet}, \emph{Neighborhood}, \emph{NYC}, \emph{Slum}, \emph{UrbanJapan}, \emph{Venice}, \emph{WesternTown}, \emph{WinterTown}. Motion profiles differ strongly across scenes: under the 15$^\circ$-quantized yaw convention (Sec.~\ref{supp:dataset_motion}), the share of 16-frame windows with net yaw change above $90^\circ$ spans $5\times$ across scenes, from 7.8\% in \emph{BrushifyUrban} to 39.0\% in \emph{Slum}, and the share of windows with $|\Delta z|{\ge}1$\,m is highest in \emph{NYC}, the most vertical environment (73.95\%).

\begin{table}[H]
\centering
\small
\setlength{\tabcolsep}{3pt}
\caption{AeroOcc benchmark scale.}
\label{tab:suppA_scale}
\begin{tabular}{lr}
\hline
Scenes & 11 \\
Episodes (train / test) & 431 (372 / 59) \\
Frames (train / test) & 41{,}497 (36{,}330 / 5{,}167) \\
Episode length (min / med / max) & 16 / 102 / 151 \\
Grid per frame & $64{\times}64{\times}32$ @ 1\,m, int32 \\
Voxel labels / storage & 5.44B / 21.8\,GB \\
Sliding 16-frame windows & 35{,}032 \\
\hline
\end{tabular}
\end{table}

The train/test split is episode-disjoint but not scene-disjoint, with all 11 environments represented in both splits. Evaluation therefore measures generalization to unseen flight trajectories within seen environments.

\subsection{Three-State Annotation Contract}
\label{supp:dataset_labels}

Each frame is annotated as a $64{\times}64{\times}32$ ego grid at 1\,m resolution over the label space $\{-1, 0, 1,\dots,10\}$: \emph{unknown} ($-1$, unobserved), \emph{free} ($0$, visibility-inferred free space), and ten \emph{semantic} classes ($1$--$10$). Over all 5.44B voxels the three states occupy 51.84\% / 44.28\% / 3.87\%. Observed semantics are sparse: the median per-frame semantic shell covers only 3.86\% of the grid (p95 6.88\%, max 11.46\%). The ten semantic classes are \emph{water}, \emph{terrain}, \emph{building}, \emph{vegetation}, \emph{vehicle}, \emph{barrier}, \emph{animal}, \emph{pole}, \emph{object}, and \emph{person}.

Semantic supervision is heavily imbalanced: the four largest classes account for 98.5\% of all semantic voxels (terrain 41.2\%, vegetation 36.7\%, building 18.3\%, water 2.3\%), while the six smallest classes jointly account for 1.5\%. We report per-class results in Supp.~D and treat this imbalance as an explicit evaluation condition rather than averaging it away.

\textbf{Free/unknown separation.} Free voxels are inferred through the visibility-based procedure described in Supp.~\ref{supp:dataset_pipeline}, whereas unknown voxels lack sufficient visibility evidence. This distinction supports the masked evaluation protocol of Supp.~\ref{supp:protocol_masked}.

\subsection{Occupancy Annotation Pipeline}
\label{supp:dataset_pipeline}

Frames are labeled from the simulator's multi-camera depth and semantic renderings by an offline \emph{two-stage} procedure. \emph{Stage~1 (semantic occupancy construction)} back-projects the depth and segmentation rasters of all five cameras, accumulates world-aligned semantic votes over the \emph{whole episode}, marks each frame's occupied voxels from that frame's own back-projected surface points, reads back the episode-level majority vote per occupied voxel, and applies four protected filtering steps; its per-frame output does not separate free from unknown (a single $-1$ label). \emph{Stage~2 (visibility-based free/unknown splitting)} takes the intermediate occupancy grid together with the current frame's vehicle yaw and reclassifies every non-semantic voxel: \emph{free} if some camera both contains the voxel in its 100$^\circ$ frustum and sees an unobstructed voxel-to-camera path (sampled against the semantic occupancy as occluders), \emph{unknown} otherwise; semantic voxels are never modified. Details and constants below. The grids are \emph{ego-centered, world-axis-aligned}: each is centered on the vehicle and translates with it, while its axes keep a fixed world orientation (NED, $z$ down) and do not rotate with vehicle yaw. The stored occupancy arrays reverse the NED vertical axis, so the height index increases upward, with b0 denoting the lowest band and b3 the highest. Consecutive grids within an episode are related by a translation (no rotation), but their origins follow the vehicle's continuous position rather than a shared integer lattice; cross-frame analyses that shift one grid into another use the displacement rounded to the nearest integer voxel, leaving a sub-voxel alignment residual. \emph{Altitude} in this paper always means $-z$ and is a frame-origin-relative quantity, \emph{not} height above ground (the NED origin does not coincide with the terrain: 78 of 431 episodes contain negative altitudes, down to $-40$\,m, and per-frame altitude spans $-40.0$ to $82.8$\,m dataset-wide). Cross-scene absolute-altitude comparisons are therefore not meaningful.

The camera rig and rasterization constants are listed in Table~\ref{tab:suppA_cameras}: five 100$^\circ$-FOV cameras hard-mounted to the vehicle --- front, left, right, down, and rear --- with mounts identical in the simulator configuration, shared pinhole intrinsics at the consumed depth raster, and valid depth of 0.1--100\,m.

\begin{table}[t]
\centering
\small
\setlength{\tabcolsep}{5pt}
\caption{Camera rig of the annotation pipeline: five $100^\circ$-FOV pinhole cameras, zero distortion, valid depth $0.1$--$100$\,m (mounts identical in the simulator configuration).}
\label{tab:suppA_cameras}
\begin{tabular}{lcc}
\hline
Camera & Mount (m, NED) & Yaw / Pitch \\
\hline
Front & $(+0.20,\ 0,\ 0)$ & $0^\circ$ / --- \\
Left  & $(0,\ -0.20,\ 0)$ & $-90^\circ$ / --- \\
Right & $(0,\ +0.20,\ 0)$ & $+90^\circ$ / --- \\
Down  & $(0,\ 0,\ +0.15)$ & $0^\circ$ / $-90^\circ$ \\
Rear  & $(-0.20,\ 0,\ 0)$ & $180^\circ$ / --- \\
\hline
\end{tabular}\\[2pt]
\end{table}

\textbf{Stage~1: episode-level semantic consolidation.} First, every valid depth pixel of all five cameras (consumed at the $256^{2}$ depth raster, $f_x{=}f_y{\approx}107.4$\,px, $c_x{=}c_y{=}128$; segmentation nearest-resampled from $512^{2}$) is back-projected \emph{over all frames of the episode} and deposits its semantic label as a vote in a world-anchored global grid (episode extent plus a 50\,m margin, 1\,m cells). Then, per frame, the frame's own back-projected surface points mark the occupied cells of its $64{\times}64{\times}32$ ego grid, and each occupied voxel receives the vote argmax at its world position (voxels with zero votes stay unlabeled). Four protected steps refine labels on the frame's occupied set: (i)~vote aggregation over 26-connected same-label components; (ii)~protected mode filtering (5$^3$ window; a flip requires $\ge$65\% of occupied neighbors and $\ge$5 agreeing counts, 2 iterations); (iii)~unlabeled occupied-voxel filling (7$^3$ window, $\ge$30\% and $\ge$3 counts, 4 iterations); (iv)~small-island relabeling (components of $\le$100 voxels flip when the 7$^3$ context holds a $\ge$50\% majority). Steps (ii) and (iv) carry an asymmetric protection: no positive label may flip into a background class (building, terrain, water, vegetation). This stage assigns semantics only: its per-frame NPY leaves every non-occupied voxel at $-1$, conflating free and unknown.

\textbf{Stage~2: visibility-based free/unknown separation.} The second stage processes each intermediate occupancy grid using only that frame's vehicle yaw read from the pose log. For every non-semantic ($-1$) voxel it asks whether any of the five cameras would see it: the camera origin is the grid center plus the mounting offset of Table~\ref{tab:suppA_cameras} rotated into the world frame by the vehicle yaw; the voxel must fall inside the camera's square $100^\circ$ pinhole frustum (half-angle $50^\circ$ on both axes); and the straight voxel-to-camera path is sampled at 20 evenly spaced points, each checked against the frame's existing semantic occupancy---one semantic voxel on the path blocks that camera. A voxel becomes \emph{free} when at least one camera is both in-frustum and unobstructed; it remains \emph{unknown} otherwise, and two safeguards apply: voxels within 1.5 voxels of the grid center stay unknown (the vehicle's own cell), and semantic voxels are never touched. The resulting free/unknown split is a visibility-based annotation, not a per-voxel readout of the depth image: \emph{free} marks ``not occluded by any observed surface from the current pose'', which is strong evidence for emptiness but no physical guarantee that every free voxel is truly empty (thin or unseen obstacles between surface observations are not modeled).

\textbf{Causality and alignment.} The two stages differ in causal scope. \emph{Occupied support} is frame-causal: a voxel is occupied in frame $t$ only if the cameras of frame $t$ observed a surface there. \emph{Semantic classes} are non-causal offline aggregates: the vote grid pools all frames of the episode, including later ones. \emph{Free/unknown} is a per-frame visibility reclassification that uses only the current pose, the camera frusta, and occlusion by the frame's semantic occupancy. The pipeline is offline densified ground truth, not a real-time causal online map. Cross-frame votes are world-aligned by construction: deposition and lookup share one world-anchored grid, $\lfloor (p-o)/1\,\mathrm{m}\rfloor$ evaluated on the same world points, and the ego grids are world-axis-aligned with translation only (all flights are pure yaw), so no cross-frame warping is involved.

\subsection{Trajectory and Motion Statistics}
\label{supp:dataset_motion}

Over all 35{,}032 16-frame sliding windows, the median net horizontal displacement is 18.79\,m (p95 43.97\,m) and the median path length 44\,m; the median net $|\Delta$yaw$|$ is $60^\circ$ (p95 $150^\circ$). Net $|\Delta z|{\ge}1$\,m in 65.96\% of windows and ${>}4$\,m in 20.18\%; 3.95\% of windows are pure vertical maneuvers (net horizontal $<$1\,m with $|\Delta z|\ge$1\,m). At the frame level, 19.4\% of steps climb or descend ($>$0.1\,m), and all flight is pure yaw: roll and pitch are exactly zero over all frames.

\textbf{Yaw convention.} All yaw statistics are the \emph{net} heading change of a 16-frame window---the difference between the first and the last frame's yaw---never a sum of per-frame increments; per-frame yaw steps are quantized to $15^\circ$ by the control interface. Because of this quantization, $>90^\circ$ corresponds to $\ge$105$^\circ$ on the grid, and we use this convention throughout (22.02\% of windows). The per-scene shares quoted in Sec.~\ref{supp:dataset_scale} use the same convention.

\textbf{Near-static content.} With the three-condition definition (net horizontal $<$1\,m, $|\Delta z|{<}$0.5\,m, $|\Delta$yaw$|{<}5^\circ$), only 3 of 35{,}032 windows (0.009\%) are near-static: the waypoint interface produces no sustained hovering, and we accordingly make no claims about slow-motion behavior.

\textbf{No timestamps.} The episode logs carry no timestamps, so physical durations and speeds (m/s) are not derivable from the data; all motion statistics above are per-frame or per-window quantities.

\subsection{Height-Band Profile}
\label{supp:dataset_bands}

Table~\ref{tab:suppA_bands} profiles the grid vertically (four bands of eight layers). Semantic content concentrates in the lower bands (8.24\% of b1 vs.\ 1.27\% of b3, a $6.5\times$ ratio), while the upper bands are predominantly free space. The dominant semantic class shifts from terrain near the ground (62\% of b0 semantics) to vegetation at the top (69\% of b3 semantics), and the observation states invert from 81.8\% unknown in b0 to 62.1\% free in b3. This vertical anisotropy motivates geometry-aware modulation of the spatial planes; the height-shared 2D gate used by GA-ESS is further supported by its parameter efficiency and by the comparison with 3D routing in Table~\ref{tab:suppD_30ep}.

\begin{table}[t]
\centering
\small
\caption{Height-band profile over all frames (percent of band voxels).}
\label{tab:suppA_bands}
\begin{tabular}{lrrr}
\hline
Band & unknown & free & semantic \\
\hline
b0 ($z$0--7)   & 81.8 & 15.7 & 2.45 \\
b1 ($z$8--15)  & 52.0 & 39.7 & 8.24 \\
b2 ($z$16--23) & 36.9 & 59.6 & 3.52 \\
b3 ($z$24--31) & 36.6 & 62.1 & 1.27 \\
\hline
\end{tabular}
\end{table}


\section{Implementation Details}
\label{supp:method_details}

\begin{table}[t]
\centering
\small
\setlength{\tabcolsep}{4.5pt}
\begin{tabular}{@{}l>{\raggedright\arraybackslash}p{1.65in}>{\raggedright\arraybackslash}p{3.0in}@{}}
\hline
Stage & Module & Shape flow \\
\hline
Enc. & label embedding & $16{\times}64{\times}64{\times}32$ indices
  $\{0,\dots,10\}$ $\rightarrow {}\times16$ \\
Enc. & 3D-CNN stems ($\times2$, spatial + temporal w/ one-hot $t$)
  & $\rightarrow (B,16,16,32,32,16)$ each \\
Enc. & projection transformers ($2$ layers, $2$ heads, dim.\ head $16$,
  MLP $32$) & per plane, pool over complement axes \\
Enc. & plane downsamplers & $tx,ty,tz$: halve $t$ axis \\
Lat. & per-plane $\mu/\log\sigma^2$ head & 6 planes, $C_{\mathrm{lat}}{=}16$ \\
\hline
Latent & $xy$ $32{\times}32$; $xz,yz$ $32{\times}16$; $tx,ty$ $8{\times}32$;
  $tz$ $8{\times}16$ & 16 ch.\ each \\
\hline
Dec. & HexplaneConvBlock $16\!\rightarrow\!64$ & grouped $3{\times}3$ convs,
  zero-init residual branch \\
Dec. & PlaneUpsamplers & temporal planes: $t$ restored to $16$ \\
Dec. & broadcast & 6 volumes $(B,16,32,32,16,64)$ \\
Dec. & \textbf{GA-ESS gates} & on $V_{xy},V_{xz},V_{yz}$ \\
Dec. & Hadamard fusion & element-wise product of 6 volumes \\
Dec. & 3D-CNN head & $64\!\rightarrow\!128$ ($1^3$), $2{\times}$ residual
  $3^3$ blocks, \\
 & & ConvT $(2,2,2)$ $\rightarrow32$, PE (3 freqs/axis), $1^3$ conv
  $\rightarrow11$ \\
\hline
\end{tabular}
\caption{VAE shape flow. Output: per-voxel $11$-way logits (free $+$ 10 semantic classes); \emph{unknown} voxels are masked.}
\label{tab:supp_vae_shapes}
\end{table}

\subsection{Notation and Grids}

A training sample is a 16-frame sequence of ego-centric occupancy grids, $T{\times}X{\times}Y{\times}Z=16\times64\times64\times32$, at 1\,m resolution. The VAE encoder compresses each sequence into six factorized planes --- three spatial ($xy$, $xz$, $yz$) and three temporal ($tx$, $ty$, $tz$) --- at the latent resolution $\bar{T}\times\bar{X}\times\bar{Y}\times\bar{Z}=8\times32\times32\times16$ with $C_{\mathrm{lat}}{=}16$ latent channels (decoder $C{=}64$): $xy$ is $32{\times}32$; $xz$ and $yz$ are $32{\times}16$; $tx$ and $ty$ are $8{\times}32$; $tz$ is $8{\times}16$. The Padded Rollout Operation (PRO)~\cite{dynamiccity} tiles the six planes into a single $56{\times}56$ image, and a stride-2 patchifier maps it to $784$ tokens of dimension $d_{\mathrm{DiT}}{=}384$, of which the $672$ inside real plane blocks are valid. Stride-2 patching halves each latent axis once more, so the patch-level 4D grid is $4\times16\times16\times8$ --- the $|\mathcal{A}|{=}8192$ space-time anchors of the 4D Geometric Anchor, in an anchor space of dimension $d{=}96$.

\subsection{VAE Architecture (Stage 1)}

We describe the GA-ESS VAE architecture used in our experiments. Our HexPlane VAE reconstructs full 16-frame sequences, whereas the external VAE baselines in Table~1 operate on individual frames and are evaluated through their respective interfaces.

\textbf{Training.} Adam, lr $10^{-3}$, MultiStepLR decays $\times0.7$ at epochs $\{50,60,70,80,90\}$, $100$ epochs, gradient-norm clip $1.0$, fp32, batch size $2$, seed $0$. Loss: class-weighted CE $+$ Lov\'asz $+0.0015\,\mathcal{D}_{\mathrm{KL}}$. Voxels enter the encoder as integer class indices; unknown ($-1$) is mapped to the free index before the 11-entry label embedding, while a validity mask excludes it from CE and Lov\'asz. Table~1 reports, for \emph{both} the uniform baseline and GA-ESS, the best masked-mIoU checkpoint on held-out data at the same 100-epoch budget (identical selection protocol on both sides).

\subsection{GA-ESS Full Specification}
\label{supp:method_gaess}

\begin{enumerate}
\item \textbf{Pool.} Each upsampled spatial plane $\tilde F_p\in\mathbb{R}^{64\times h_p\times w_p}$ is adaptive-average-pooled to its coarse target: $xy\!\rightarrow\!(8,8)$, $xz\!\rightarrow\!(8,1)$, $yz\!\rightarrow\!(8,1)$.
\item \textbf{Lift.} The three pooled maps are expanded along their missing axis and concatenated to a $(B,192,8,8,1)$ volume (zero-copy expand).
\item \textbf{Router.} $h_\rho=\mathrm{Conv}_{1\times1\times1}(192\!\to\!16) \rightarrow\mathrm{GELU}\rightarrow\mathrm{Conv}_{1\times1\times1}(16\!\to\!3)$; output logits $r\in\mathbb{R}^{B\times3\times8\times8\times1}$. No spatial convolution: the router is strictly point-wise in $(x,y,z)$.
\item \textbf{Gate.} $g_p(v)=1+\alpha_p\tanh(\hat r_p(v))$, $\alpha_p=0.8\tanh(\beta_p)$, $\beta_p$ zero-initialized ($g\equiv1$ at init; $g\in(0.2,1.8)$ always); $\hat r=$ trilinear interpolation to $(32,32,16)$; with grid $z{=}1$ the gate is constant along height. Gates multiply the broadcast volumes of $xy/xz/yz$ only (broadcast over $T$ and $C$); $tx/ty/tz$ and the Hadamard operator are untouched.
\end{enumerate}

The module adds $3{,}142$ parameters ($+0.19\%$) and is constructed after all shared modules, so shared weights initialize identically to the baseline at equal seed (single-variable comparisons).

\subsection{4D Geometric Anchor Full Specification}

Anchor instances are inserted after transformer blocks 4 and 8 and use a $96$-dimensional anchor space.

\textbf{Index construction} (built once, static): the PRO patch grid ($28{\times}28$) holds $784$ cells, $672$ valid ($xy{:}256$, $xz{:}128$, $yz{:}128$, $tx{:}64$, $ty{:}64$, $tz{:}32$). For every patch-level coordinate $\mathbf{a}=(t,x,y,z)\in [4]\times[16]\times[16]\times[8]$ the builder looks up the six valid cells covering $\mathbf{a}$ (one per plane) and stores the $8192\times6$ anchor-to-token table; per-token anchor counts $c_i$ are constants $\{32,64,64,128,128,256\}$.

\textbf{Forward pass} (per instance, after DiT blocks $4$ and $8$; tokens $x\in\mathbb{R}^{B\times672\times384}$, timestep embedding $e_t\in\mathbb{R}^{B\times384}$):
\begin{align*}
q_{\mathbf{a},k} &= W^{\mathrm{in}}_k\,x_{\tau_k(\mathbf{a})},
  &&\textstyle W^{\mathrm{in}}_k\in\mathbb{R}^{96\times384},\\
s_{\mathbf{a},k} &= \langle q_{\mathbf{a},k},\,W_t e_t\rangle/\sqrt{96} + b_k,
  &&\textstyle\alpha_{\mathbf{a},k}=\mathrm{softmax}_k(s_{\mathbf{a},k}),\\
f_{\mathbf{a}} &= \textstyle\sum_k \alpha_{\mathbf{a},k}\,q_{\mathbf{a},k},\\
m_i &= \tfrac{1}{c_i}\textstyle\sum_{\mathbf{a}:\,\tau_{p(i)}(\mathbf{a})=i} f_{\mathbf{a}},\\
x_i &\leftarrow x_i + W^{\mathrm{out}}_{p(i)}\,m_i.
\end{align*}
The maps $W^{\mathrm{in}}_k$ carry no bias; the softmax runs over the six planes of a single anchor only; the scatter $m_i$ is accumulated per token index and normalized by the constant counts $c_i$; and $W^{\mathrm{out}}_k\in\mathbb{R}^{384\times96}$ are zero-initialized, so each instance is an exact identity at initialization. Two instances (after blocks 4 and 8) add $958{,}476$ parameters ($\approx$0.96M).

\subsection{Vertical-Motion Bridge (VMB)}
\label{supp:method_vmb}

The bridge adds an auxiliary-supervised, self-predicted vertical-motion branch to the denoiser ($+307{,}600$ parameters). A lightweight head mean-pools the post-anchor token features after block~8 (over the $672$ valid tokens), concatenates the pooled feature with the timestep embedding, and predicts the window's per-frame vertical displacement relative to the first frame, $\hat{dz}\in\mathbb{R}^{16}$ (an MLP head, $768{\to}384{\to}16$). Displacements are in meters relative to the first frame, with NED $z$ down (so ascent is negative and $dz[0]=0$). Ground-truth $dz$ enters training only through a SmoothL1 auxiliary loss ($\lambda{=}0.01$ in the main model) and is never a network input. The self-predicted $\hat{dz}$ passes through a zero-initialized projection and is added to the AdaLN condition of block~9 only, as a token-shared modulation; the final layer consumes the unmodulated condition. At sampling time $\hat{dz}$ is recomputed from the generated intermediate state at every denoising step, so no external motion input is required. The checkpoint behavior of this configuration is discussed in Sec.~\ref{supp:results_training}.

\subsection{DiT and Sampling}
\label{supp:method_dit}

The denoiser backbone is DiT-DC/2; all constants below follow the configuration used in our generation experiments.

\begin{itemize}
\item PRO-packed image: $(B,16,56,56)$; rows $=\bar X+\bar T+\bar Z$, columns $=\bar Y+\bar Z+\bar T$; layout $[xy|xz|tx^{\top};\,ty|tz;\,yz^{\top}]$ with zero padding.
\item DiT-DC/2: depth $16$, hidden $384$, $8$ heads, patch $2$, adaLN-Zero (timestep MLP $\rightarrow$ per-block shift/scale/gate), learned variance ($2C_{\mathrm{lat}}$ output channels), zero-initialized final layer.
\item Diffusion: linear $\beta$ schedule, $1000$ steps; the model predicts $\epsilon$ (16 channels) and a learned-range variance (16 channels). The $\epsilon$-MSE is masked to the $672$ valid tokens, while the variational variance term is computed over the packed grid without this mask; the VMB SmoothL1 auxiliary term is added with weight $\lambda{=}0.01$ (Sec.~\ref{supp:method_vmb}). EMA decay $0.9999$; Adam lr $10^{-4}$, no weight decay.
\item Sampling (all of our DiT/PRO runs, including the retrained DynamicCity baseline): EMA weights, $1000$-step ancestral sampling from $\mathcal{N}(0,I)$ on the packed grid; no classifier-free guidance; no history, trajectory, altitude, scene, or command embedding is active; and no external conditioning is used during unconditional generation --- inference is unconditional end-to-end.
\item Two-stage protocol: the VAE is frozen when latents are exported; the DiT trains on the exported rollouts; at sampling, each configuration uses its corresponding frozen VAE decoder. For the checkpoint-swept configurations (DynamicCity and our AeroOcc variants), we select the checkpoint with the lowest FID under the same evaluation protocol (Sec.~\ref{supp:results_training}).
\end{itemize}

\section{Evaluation Protocol}
\label{supp:protocol}

\subsection{Frozen Evaluation Windows}
\label{supp:protocol_windows}

Generation is evaluated on a fixed set of 299 non-overlapping 16-frame windows constructed from the 59 held-out test episodes using a stride of 16. Each episode is partitioned into consecutive windows starting at frames $0,16,32,\ldots$, retaining only complete 16-frame windows. This yields 4{,}784 evaluation frames, with $N_{\mathrm{real}}=N_{\mathrm{generated}}=4{,}784$ for each sampling seed. All generation methods are evaluated on the same fixed window set.

\textbf{History-complete windows.} Of the 299 evaluation windows, 240 have a complete preceding 16-frame history and are used for the history-dependent copy-paste baselines in Sec.~\ref{supp:protocol_cp}. All 299 windows are used for the unconditional generation results in Table~2. The trajectory-conditioned comparison in Fig.~6(b) is evaluated separately and is not included in this protocol; details of our conditional model are provided in Sec.~\ref{supp:results_qualitative}.

\subsection{Masked Reconstruction Metrics}
\label{supp:protocol_masked}

All reconstruction metrics are \emph{masked}: voxels labeled unknown in the ground truth are excluded from scoring for every method. \emph{mIoU} (Table~1) is the unweighted mean of per-class IoU over the ten semantic classes; \emph{Occ IoU} is the \emph{binary occupied-vs-free IoU} (micro-averaged over observed voxels, class labels ignored) --- not an occupied-only semantic mIoU. All rows share one voxel-weighted statistic over stride-1 evaluation windows: per-frame baselines are inferred once per frame and their error counts are weighted by window coverage. Both metrics are computed over the full held-out test set, so the 59.80 and 63.87 values are full-set scores. The label space is $11$-way (free $+$ 10 semantic): the network never predicts unknown --- the dataset carries three states (unknown / free / semantic), the network outputs free $+$ 10 semantic classes, and unknown enters only as a mask, ignored by the training losses and supplied by the ground-truth mask in generation evaluation (Sec.~\ref{supp:protocol_fid}). Per-class and per-band decompositions are in Supp.~D.

\subsection{Generation Metrics and Feature Space}
\label{supp:protocol_fid}

For each sampling seed, FID, KID, precision, and recall are computed between 4{,}784 real frames and 4{,}784 generated frames in the embedding space of an \emph{independent}, frozen 3D autoencoder (not our VAE), whose checkpoint is fixed across all evaluations. Inputs are encoded as 12-channel one-hot grids (channel 0 unknown, channel 1 free, channels 2--11 semantic classes 1--10) with a shared evaluation masking rule: wherever the paired real frame is unknown, the generated frame is set to unknown before encoding. For evaluation, each generated window is assigned the observation masks of the corresponding indexed real window in the frozen evaluation set; this assignment is shared across all methods and sampling seeds. Generation quality is thus measured \emph{on the ground-truth observed support}: sampling itself is unconditional, the mask enters only at the evaluation stage, and the ability to generate observation masks is not tested; the same encoder and rule are applied to real and generated frames, so all methods are compared under one protocol. FID and KID are \emph{global} distribution metrics, not per-sample scores. All methods are evaluated on the same 299 windows while retaining their respective generation interfaces. The sampling configuration of our DiT/PRO rows is specified in Sec.~\ref{supp:method_dit}; DOME keeps its native generator, and its 10-frame output is padded to 16 frames by replicating the final frame. History-conditioned forecasting methods are excluded from the unconditional generation comparison because they receive observed history as input.

\subsection{Training Seeds vs.\ Sampling Seeds}
\label{supp:protocol_seeds}

Training seeds are fixed and identical across comparable configurations; the VAE is trained with seed 0 (see Sec.~\ref{supp:method_gaess} for the GA-ESS initialization detail). Sampling variability is evaluated using three sampling seeds. The retrained DynamicCity baseline and our AeroOcc configurations included in the checkpoint sweep follow the same checkpoint-selection protocol, with the lowest-FID checkpoint selected for each configuration (Table~\ref{tab:suppD_curves}). Per-seed records are retained for our configurations; the 4D Anchor per-seed FID values are 74.21, 68.36, and 70.83 (mean 71.13). Statistical significance is assessed using the paired bootstrap over evaluation windows described in Sec.~\ref{supp:protocol_boot}, rather than by comparing seed means alone.

\subsection{Paired Bootstrap}
\label{supp:protocol_boot}

Seed means alone do not expose how sensitive a comparison is to the evaluation sample itself. Statistical uncertainty is estimated using a \emph{paired, window-block} bootstrap over the 299 evaluation windows. The resampling unit is one 16-frame evaluation window: windows are redrawn with replacement on the generated side (the real reference set stays fixed), and the \emph{same} drawn window indices are used for both configurations of a pair, reducing variation due to window composition; each drawn window contributes its three sampling-seed groups to both sides ($299\times3$ paired groups per replicate, $2{,}000$ replicates), and the confidence interval is the 2.5/97.5 percentile band of the resulting paired $\Delta$FID distribution. The interval quantifies sampling uncertainty over \emph{this frozen window set} --- it is not an episode-cluster bootstrap and does not estimate cross-episode or unseen-scene generalization. It is also conditional on the selected checkpoints and does not include checkpoint-selection uncertainty. Note also that the paired difference and the seed means are different statistics: the difference between the mean per-seed FID scores is $2.65$ ($73.78 \to 71.13$), whereas the pooled-feature point estimate yields a paired $\Delta$FID of $+2.49$ with a 95\% CI of $[-2.08, +7.23]$, which \emph{contains zero}. The anchor's FID improvement is therefore directionally consistent across seeds but \emph{not statistically resolved} under this protocol, and precision decreases slightly ($0.1460 \to 0.1448$).

\subsection{Geometry-Aligned Copy-Paste Baselines}
\label{supp:protocol_cp}

The copy-paste (CP) family is a geometry-grounded reference for how much of a future window is mechanically determined by the past. A CP predictor warps the observations of an $n$-frame history into the future frame's coordinates (the grids are world-aligned translations within an episode) and writes, for every future voxel, the \emph{newest} valid history observation (first-write wins). Two pose variants: \textbf{f} (planar-only alignment) uses the true horizontal displacement $(dx, dy)$ with $dz{=}0$ --- a deliberately information-poor diagnostic setting (the fine-tuned conditional variants of Fig.~6(b) additionally receive vertical displacement in the trajectory condition) --- while \textbf{o} (full-3D oracle alignment) additionally uses the true $dz$ and is a reference, not a like-for-like baseline. Scoring splits: \emph{Overlap} (ground-truth-valid voxels also covered by the history union) and \emph{GT observed} (all ground-truth-valid voxels, i.e.\ GT ${\ne}$unknown). Metrics are voxel accuracy and semantic mIoU over classes 1--10 (aggregated confusion matrix, absent classes not counted), pooled over the 16 future frames.

\begin{table}[t]
\centering
\small
\setlength{\tabcolsep}{4pt}
\caption{Copy-paste baselines on the 240 history-complete windows of the frozen 299-window protocol (59 windows with start index $<$16 lack a complete preceding history and are excluded here). f = planar-only alignment ($dz{=}0$), o = full-3D oracle alignment (true $dz$). Overlap: voxels observed in both history and future GT; GT observed: all observed voxels in the future GT.}
\label{tab:suppC_cp}
\begin{tabular}{lcccc}
\hline
 & \multicolumn{2}{c}{Overlap} & \multicolumn{2}{c}{GT observed} \\
Variant & Acc & Sem mIoU & Acc & Sem mIoU \\
\hline
CP1f  & 96.36 & 43.19 & 61.56 & 27.09 \\
CP1o  & 99.15 & 77.33 & 61.58 & 48.27 \\
CP16f & 95.63 & \textbf{41.17} & 76.12 & 34.71 \\
CP16o & 98.93 & \textbf{74.23} & 75.49 & 59.92 \\
\hline
\end{tabular}
\end{table}

Table~\ref{tab:suppC_cp} shows that correct vertical alignment is far more consequential for semantic agreement than for overall occupancy accuracy in this diagnostic: granting the true $dz$ (f $\rightarrow$ o with the same 16-frame history) moves Overlap voxel accuracy from 95.63 to 98.93 ($+3.3$pp) but semantic mIoU from 41.17 to 74.23 ($+33.1$pp). Since accuracy and mIoU aggregate differently and are differently sensitive to rare classes, we read this as evidence that semantic agreement is particularly sensitive to vertical misalignment under the copy-paste protocol, not as a general ranking of semantic versus geometric information. Copy quality also collapses once unobserved voxels count: on GT observed the best CP variant reaches only 59.92 semantic mIoU, because copy-paste has no content for voxels the history never observed. Correctly aligned copy-paste, finally, assigns \emph{nothing} to newly observed regions by construction, whereas misaligned variants leak stale, wrongly-heighted content into them. These results illustrate the limitations of direct history reuse and motivate the generation of newly observed spatial content.

\subsection{Coverage Transitions}
\label{supp:protocol_coverage}

To quantify how much of a future occupancy sequence can be recovered from past observations, we compare each 16-frame future window with the union of its preceding 16 frames. Across 28{,}698 windows from 431 episodes, 22.3\% of future-observed voxels are not covered by the history, and 84.0\% of these newly observed voxels lie outside the spatial extent of the historical grids. Among voxels observed in both history and future, voxel labels agree in 98.88\% of cases (including free space and semantic classes). These results indicate that future occupancy sequences contain substantial new spatial content that cannot be recovered by simply propagating historical observations. This is a dataset-wide history-coverage diagnostic, separate from the unconditional generation evaluation on 299 fixed test windows described in Sec.~\ref{supp:protocol_windows}.

\section{Additional Results}
\label{supp:results}

\subsection{Budget-Matched Design Ablations}
\label{supp:results_30ep}

Table~\ref{tab:suppD_30ep} reports the design-ablation matrix at a matched 30-epoch budget (the capacity oracle is probed at the same budget). \emph{Static compression is not enough}: replacing the adaptive gate with a static resolution reallocation (SR-yz) reaches only 59.42 masked mIoU, below even the 100-epoch uniform baseline. \emph{Adaptive modulation is the active ingredient}: the 2D gate reaches 62.08 at 30 epochs, already above the uniform baseline's \emph{100-epoch} best checkpoint (59.80), so the gain is not explained by longer training. \emph{Height-shared 2D also outperforms 3D routing at matched budget} (62.08 vs.\ 61.30), an experimental observation consistent with the vertical anisotropy of the data (Supp.~A.5). The channel oracle attains the highest absolute masked mIoU of the matrix (63.32) but at $+24.5\%$ parameters, versus $+0.19\%$ for the gates: the case for GA-ESS is parameter efficiency at near-oracle reconstruction quality, not absolute superiority in every setting. The full 100-epoch run of the 2D design is the GA-ESS model reported in Table~1 (63.87 masked mIoU, 70.27 binary occupancy IoU); the Hadamard fusion that GA-ESS modulates is kept in all variants.

\begin{table}[t]
\centering
\small
\caption{Budget-matched VAE design ablations (30 epochs, identical protocol; masked mIoU, \%). SR-yz statically downsamples the $yz$ plane's height axis ($32{\times}16\to32{\times}8$); the channel oracle doubles the latent channel count ($16\to32$). The uniform baseline has no 30-epoch run and is therefore not listed; its 100-epoch best checkpoint (59.80) is the reference in Table~1.}
\label{tab:suppD_30ep}
\begin{tabular}{lcc}
\hline
Variant & Params & Masked mIoU \\
\hline
Static compression (SR-yz) & $+$0.28\% & 59.42 \\
Gate 3D ($8{\times}8{\times}4$) & $+$0.19\% & 61.30 \\
Gate 2D ($8{\times}8$, $z$-shared) & $+$0.19\% & 62.08 \\
Channel oracle ($32$ ch) & $+$24.5\% & 63.32 \\
\hline
\end{tabular}
\end{table}

\subsection{Per-Class Reconstruction}
\label{supp:results_perclass}

Table~\ref{tab:suppD_perclass} reports per-class IoU for the selected GA-ESS checkpoint (63.87 mIoU). Water, animal, and terrain achieve the highest IoUs (79.46, 78.98, 74.71), whereas object, person, and pole remain more challenging (45.41, 55.16, 56.94); the class ordering follows the imbalance ranking of Supp.~A.2 only loosely. Given the strong class imbalance --- six of the ten classes jointly hold only 1.5\% of semantic voxels (Supp.~A.2) --- results for rare classes should be read in light of their limited spatial and scene coverage. (Binary occupancy IoU, 70.27 in Table~1, is micro-averaged over occupied-vs-free voxels while semantic mIoU is macro-averaged over ten classes; the two aggregations are not directly comparable, so their difference does not decompose the residual error.)

\begin{table}[t]
\centering
\small
\setlength{\tabcolsep}{4pt}
\caption{GA-ESS per-class IoU (\%) on the held-out test set under the masked evaluation protocol. P/R denote per-class precision/recall.}
\label{tab:suppD_perclass}
\begin{tabular}{lccc}
\hline
Class & IoU & P & R \\
\hline
water      & 79.46 & 94.11 & 83.62 \\
animal     & 78.98 & 90.28 & 86.32 \\
terrain    & 74.71 & 83.18 & 88.01 \\
vehicle    & 67.11 & 72.00 & 90.81 \\
barrier    & 63.78 & 79.99 & 75.89 \\
vegetation & 58.71 & 67.11 & 82.43 \\
building   & 58.44 & 65.46 & 84.49 \\
pole       & 56.94 & 69.67 & 75.70 \\
person     & 55.16 & 82.54 & 62.44 \\
object     & 45.41 & 56.50 & 69.84 \\
\hline
mean & 63.87 & & \\
\hline
\end{tabular}
\end{table}

\subsection{Per-Band Reconstruction}
\label{supp:results_bands}

Masked mIoU by height band (bands of 8 layers, classes absent from a band excluded) is 63.57 and 64.05 in the lower two bands and drops to 60.87 and 36.51 in the upper two bands; the highest band also has the lowest semantic occupancy density (1.27\%, Supp.~A.5).

\subsection{Training Dynamics and Checkpoint Selection}
\label{supp:results_training}

\begin{table}[t]
\centering
\small
\setlength{\tabcolsep}{4pt}
\caption{Checkpoint-wise generation metrics on the 40k-step grid (299-window frozen protocol; mean$\pm$std over three sampling seeds; KID is reported as unscaled, unbiased MMD$^2$). Each configuration's best checkpoint---the value reported in Table~2---is bolded.}
\label{tab:suppD_curves}
\begin{tabular}{llcccc}
\hline
Configuration & Step & FID$\downarrow$ & KID$\downarrow$ & Prec$\uparrow$ & Rec$\uparrow$ \\
\hline
\multicolumn{6}{l}{\emph{DynamicCity retrained (PRO DiT, baseline VAE)}}\\
 & 40k & 90.66$\pm$5.65 & 380.85$\pm$20.82 & 0.1229$\pm$0.0066 & 0.2385$\pm$0.0116 \\
 & 80k & \textbf{85.48}$\pm$8.20 & \textbf{360.33}$\pm$34.14 & 0.1373$\pm$0.0042 & 0.2739$\pm$0.0342 \\
 & 120k & 91.29$\pm$7.39 & 401.05$\pm$33.48 & 0.1351$\pm$0.0060 & 0.3072$\pm$0.0062 \\
 & 160k & 94.69$\pm$7.62 & 420.93$\pm$36.41 & 0.1345$\pm$0.0044 & 0.2812$\pm$0.0246 \\
 & 200k & 92.53$\pm$6.25 & 408.23$\pm$29.54 & 0.1298$\pm$0.0040 & 0.2678$\pm$0.0150 \\
 & 240k & 94.23$\pm$5.47 & 417.13$\pm$26.01 & 0.1292$\pm$0.0038 & 0.2754$\pm$0.0296 \\
 & 280k & 93.62$\pm$4.82 & 414.26$\pm$21.30 & 0.1292$\pm$0.0076 & 0.2683$\pm$0.0337 \\
\hline
\multicolumn{6}{l}{\emph{GA-ESS VAE $+$ PRO DiT}}\\
 & 40k & 81.50$\pm$7.62 & 314.62$\pm$54.31 & 0.1652$\pm$0.0058 & 0.2416$\pm$0.0146 \\
 & 80k & 82.38$\pm$8.09 & 345.32$\pm$50.20 & 0.1531$\pm$0.0110 & 0.2349$\pm$0.0056 \\
 & 120k & 85.85$\pm$9.16 & 369.51$\pm$57.33 & 0.1328$\pm$0.0008 & 0.2194$\pm$0.0209 \\
 & 160k & 81.57$\pm$9.08 & 348.13$\pm$60.58 & 0.1390$\pm$0.0027 & 0.2552$\pm$0.0437 \\
 & 200k & 77.28$\pm$8.69 & 326.98$\pm$55.33 & 0.1416$\pm$0.0074 & 0.2499$\pm$0.0233 \\
 & 240k & 75.23$\pm$8.34 & 318.50$\pm$54.08 & 0.1431$\pm$0.0030 & 0.2453$\pm$0.0295 \\
 & 280k & \textbf{73.78}$\pm$8.37 & \textbf{307.67}$\pm$48.38 & 0.1460$\pm$0.0097 & 0.2476$\pm$0.0086 \\
\hline
\multicolumn{6}{l}{\emph{$+$ 4D anchor}}\\
 & 40k & 103.00$\pm$2.59 & 395.47$\pm$27.37 & 0.0945$\pm$0.0030 & 0.1925$\pm$0.0208 \\
 & 80k & 79.33$\pm$2.85 & 301.25$\pm$21.55 & 0.1493$\pm$0.0021 & 0.2660$\pm$0.0459 \\
 & 120k & 76.53$\pm$6.70 & 255.94$\pm$33.50 & 0.1567$\pm$0.0007 & 0.2579$\pm$0.0067 \\
 & 160k & 74.26$\pm$5.31 & 282.79$\pm$33.21 & 0.1384$\pm$0.0064 & 0.2610$\pm$0.0330 \\
 & 200k & 73.37$\pm$5.36 & 293.97$\pm$32.39 & 0.1461$\pm$0.0060 & 0.2753$\pm$0.0427 \\
 & 240k & 73.15$\pm$4.63 & 297.40$\pm$31.07 & 0.1460$\pm$0.0071 & 0.2851$\pm$0.0085 \\
 & 280k & \textbf{71.13}$\pm$2.94 & \textbf{289.75}$\pm$21.13 & 0.1448$\pm$0.0073 & 0.2752$\pm$0.0235 \\
\hline
\multicolumn{6}{l}{\emph{$+$ 4D anchor $+$ VMB ($\lambda{=}0.01$)}}\\
 & 40k & 165.73$\pm$2.61 & 392.72$\pm$9.91 & 0.1126$\pm$0.0028 & 0.1596$\pm$0.0477 \\
 & 80k & \textbf{52.95}$\pm$0.99 & \textbf{174.99}$\pm$12.83 & 0.1389$\pm$0.0066 & 0.2155$\pm$0.0279 \\
 & 120k & 78.64$\pm$6.46 & 338.50$\pm$37.11 & 0.1412$\pm$0.0100 & 0.2347$\pm$0.0271 \\
 & 160k & 82.15$\pm$8.34 & 357.95$\pm$48.52 & 0.1465$\pm$0.0104 & 0.2212$\pm$0.0235 \\
 & 200k & 80.88$\pm$9.86 & 345.90$\pm$49.47 & 0.1397$\pm$0.0102 & 0.2173$\pm$0.0365 \\
 & 240k & 78.18$\pm$8.57 & 331.47$\pm$42.45 & 0.1406$\pm$0.0081 & 0.2525$\pm$0.0352 \\
 & 280k & 83.84$\pm$8.45 & 374.43$\pm$44.61 & 0.1401$\pm$0.0030 & 0.2684$\pm$0.0403 \\
\hline
\end{tabular}
\end{table}

For each configuration included in the checkpoint sweep, Table~2 reports the checkpoint with the lowest FID under the same evaluation protocol. Table~\ref{tab:suppD_curves} presents checkpoint-wise results at 40k-step intervals from 40k to 280k, using the same 299 evaluation windows and three sampling seeds. The retrained DynamicCity baseline achieves its lowest FID at 80k steps (85.48), whereas GA-ESS$+$PRO and GA-ESS$+$Anchor reach their lowest FIDs at 280k steps (73.78 and 71.13, respectively). GA-ESS$+$Anchor$+$VMB achieves its lowest FID at 80k steps (52.95), but its generation quality degrades at later checkpoints. This behavior may reflect a mismatch between the diffusion training objective and iterative sampling with self-predicted vertical motion, although the underlying cause remains uncertain. The same checkpoint-selection criterion is applied to all four configurations. Since checkpoint selection is performed on the evaluation windows themselves, the reported generation metrics are not fully independent test estimates.



\subsection{Qualitative Results}
\label{supp:results_qualitative}


Figures~\ref{fig:supp_gen}--\ref{fig:supp_cond_first} present qualitative results for unconditional generation and three conditional fine-tuning settings. All panels are voxel renders using a consistent ten-class semantic color palette (free space transparent, unknown gray) with one fixed camera per window; no per-sample metrics are reported, since FID and KID are global distribution metrics.

The trajectory-conditioned variant is initialized from the 80k-step unconditional AeroOcc checkpoint, whose denoiser contains the 4D geometric anchor and the vertical-motion bridge. The command- and first-frame-conditioned variants are subsequently fine-tuned from the trajectory-conditioned model, with their conditioning modules adapted accordingly. The GA-ESS VAE remains frozen throughout conditional fine-tuning. Each variant newly initializes a small condition embedder whose output is added to the adaLN timestep conditioning, and training resumes with the same diffusion objective and vertical-motion auxiliary loss as the unconditional model. These conditional demonstrations are qualitative extensions and are not part of the unconditional generation comparison in Table~2.

\subsubsection{Unconditional Generation}
\label{supp:results_gen}

\begin{figure}[!t]
\centering
\includegraphics[width=\textwidth]{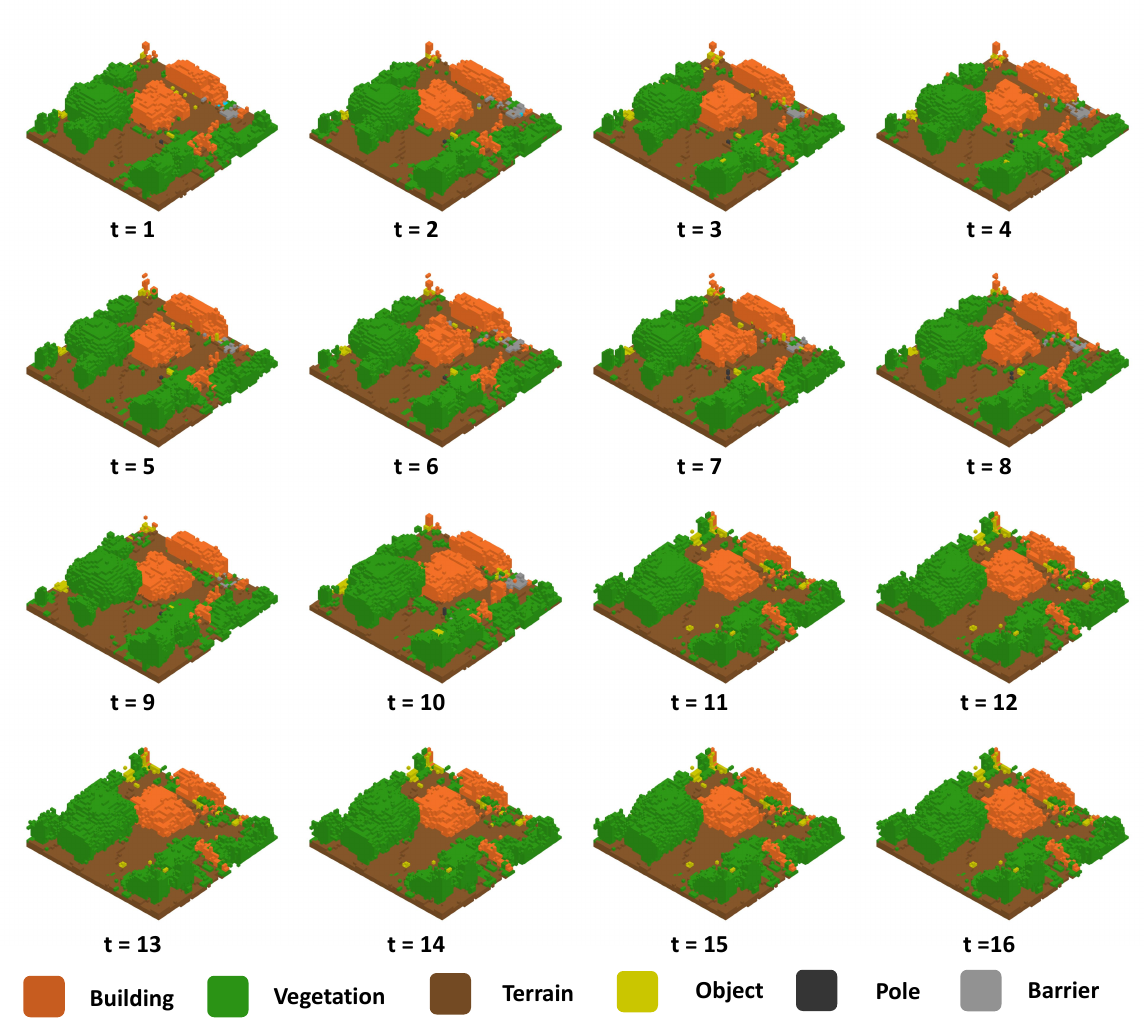}
\caption{Unconditional generation: one complete 16-frame window sampled by the main model from pure noise (no trajectory, command, or scene conditioning); all frames $t{=}1$--$16$ are shown in order.}
\label{fig:supp_gen}
\end{figure}

Figure~\ref{fig:supp_gen} shows a complete 16-frame sequence sampled unconditionally by AeroOcc from Gaussian noise. All frames are presented in temporal order to illustrate the evolution and spatial coherence of the generated occupancy.

\subsubsection{Trajectory-Conditioned Generation}
\label{supp:results_cond}

\begin{figure}[!t]
\centering
\includegraphics[width=\textwidth]{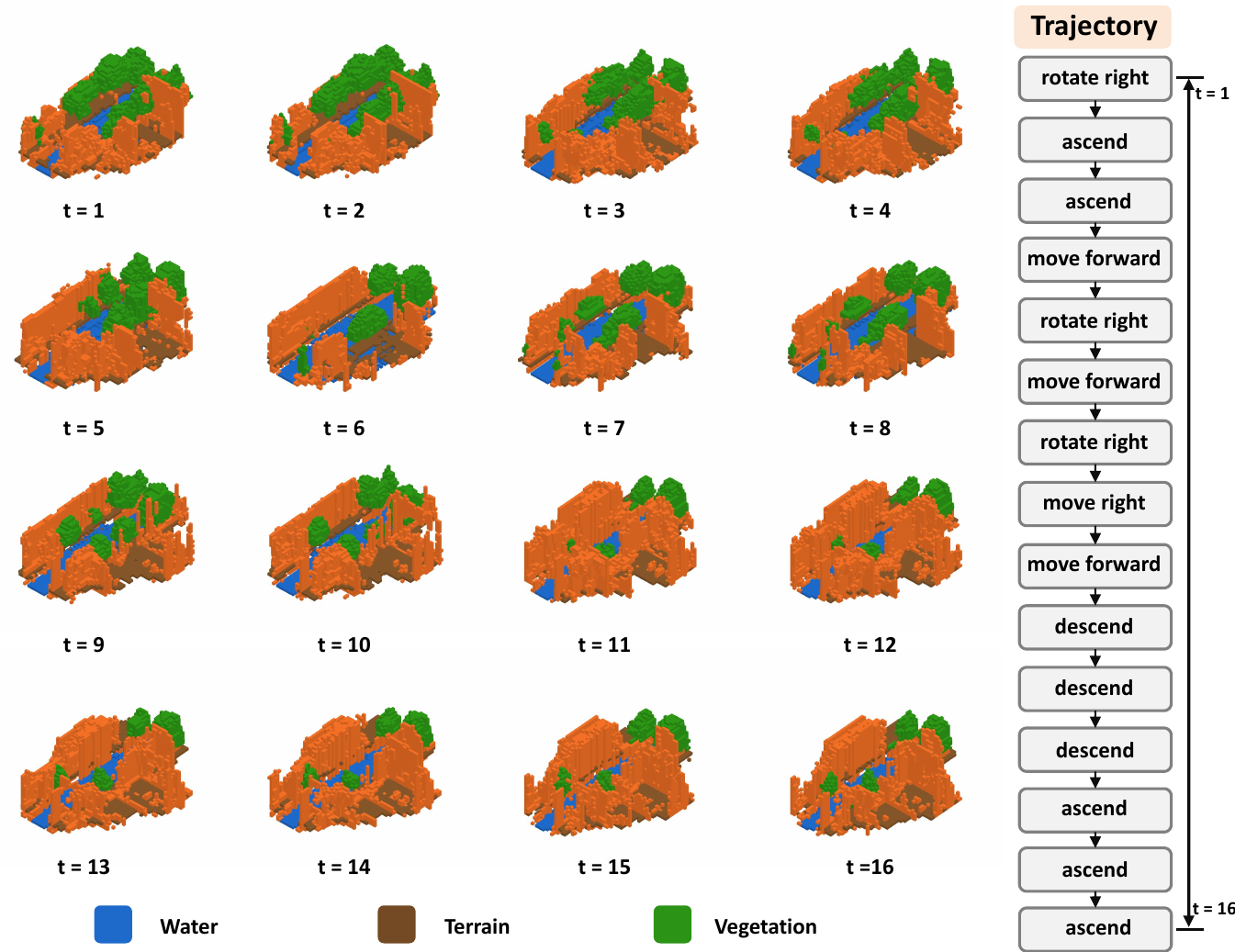}
\caption{Trajectory-conditioned generation: a complete 16-frame window generated by a trajectory-conditioned fine-tune, driven by the planned 16-frame trajectory (per-frame displacement, heading, and vertical displacement; 15 inter-frame actions), visualized at right as the discrete waypoint actions of the benchmark's navigation agent. Frames $t{=}1$--$16$ in order.}
\label{fig:supp_cond_traj}
\end{figure}

Figure~\ref{fig:supp_cond_traj} conditions generation on a complete planned 16-frame trajectory (15 inter-frame actions), with per-frame planar displacement, heading, and vertical displacement, after 70 fine-tuning epochs; the right panel shows the corresponding discrete waypoint actions. The figure renders all 16 frames of one generated window in order. Water, terrain, and vegetation remain identifiable as the viewpoint and spatial position change, and consecutive frames retain recognizable structure rather than jumping between unrelated scenes. The sequence therefore reads as a continuous rollout under a detailed motion condition. Because this demonstration has no paired ground-truth sequence evaluated frame by frame, we treat it as a qualitative illustration of temporal evolution under trajectory conditioning, not as evidence of precise trajectory tracking or validated motion control.

\subsubsection{Single-Command Generation}
\label{supp:results_instr}

\begin{figure}[!t]
\centering
\includegraphics[width=0.78\textwidth]{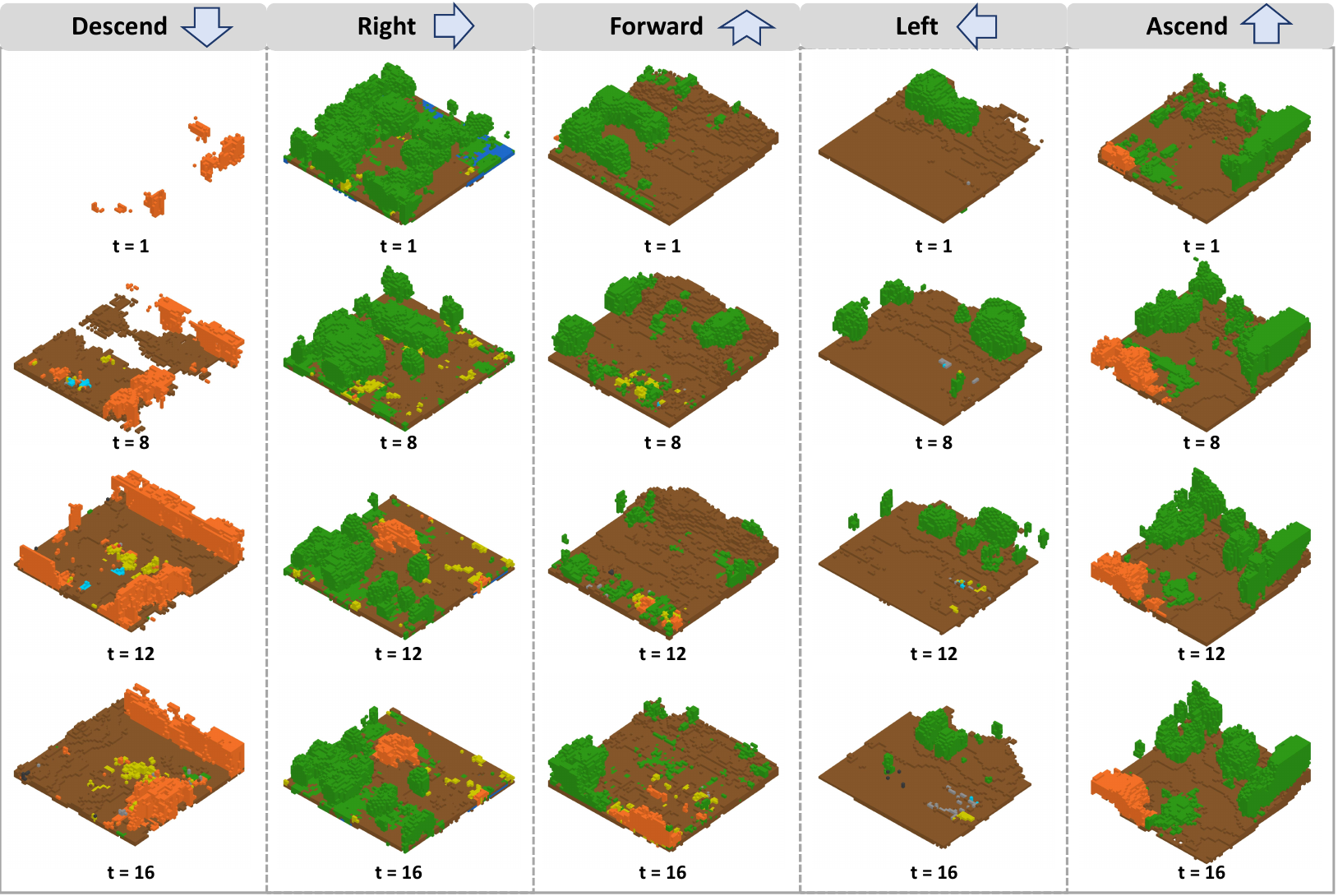}
\caption{Single-command generation: each column is a 16-frame window generated by a command-conditioned fine-tune from one motion command (labeled above each column; five of the six command classes are shown), held constant over the window; frames $t\in\{1,8,12,16\}$ are shown.}
\label{fig:supp_cond_instr}
\end{figure}

Figure~\ref{fig:supp_cond_instr} illustrates single-command-conditioned generation after 80 fine-tuning epochs, using one of six motion commands (static, forward, left, right, ascend, and descend) held constant throughout a 16-frame sequence. Five of the six commands are visualized at $t{=}1,8,12,16$. This provides a more compact conditioning interface than a complete trajectory. Since the columns are sampled independently, the examples illustrate qualitative behavior rather than controlled command-response differences.

\subsubsection{First-Frame and Trajectory-Conditioned Generation}
\label{supp:results_first}

\begin{figure}[!t]
\centering
\includegraphics[width=0.80\textwidth]{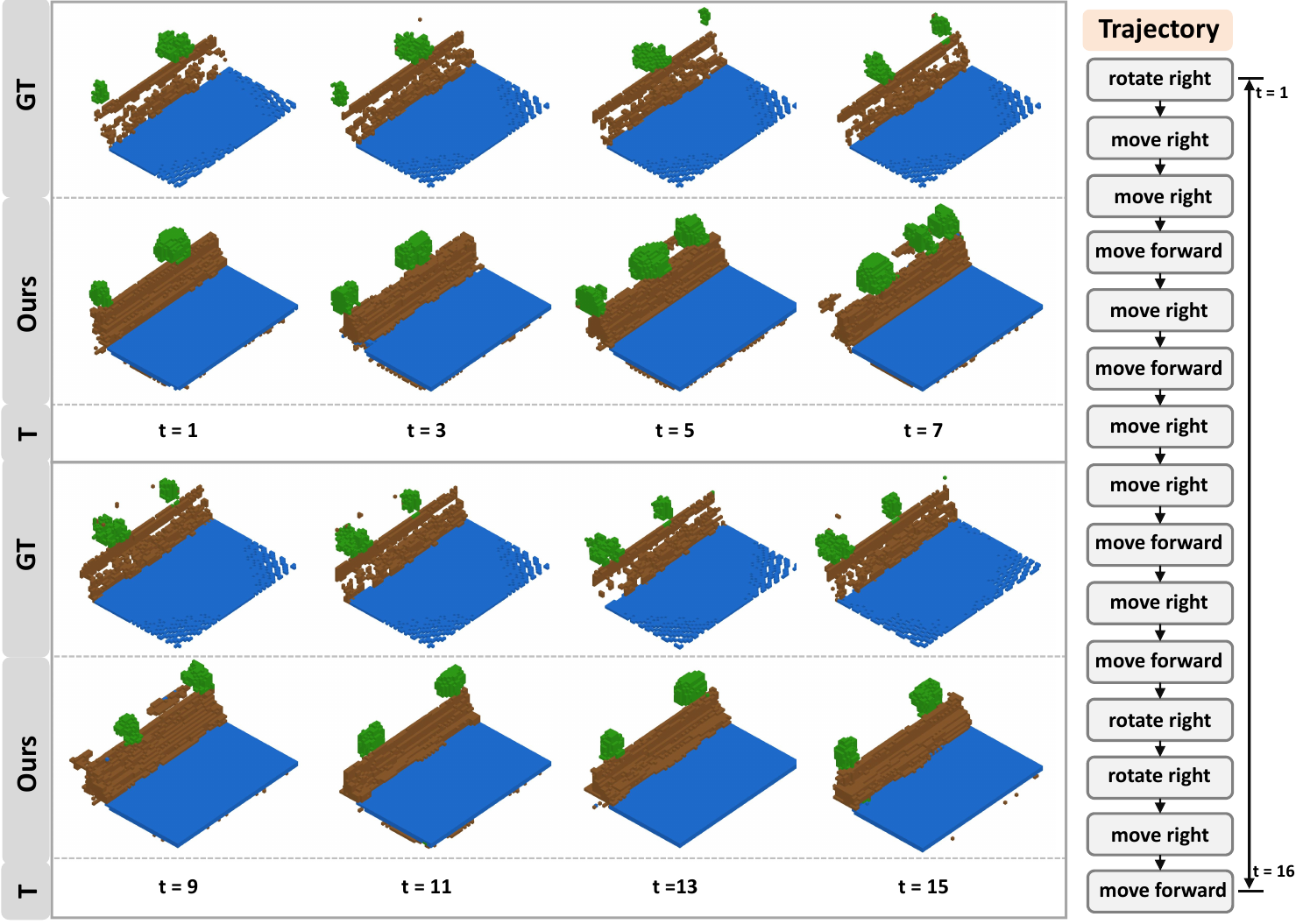}
\caption{First-frame-and-trajectory-conditioned generation: given the observed first frame and the planned 16-frame trajectory (15 inter-frame actions; right), the fine-tuned model generates the full window (\emph{Ours}); the recorded flight is shown for reference (\emph{GT}). Odd frames $t\in\{1,3,\dots,15\}$.}
\label{fig:supp_cond_first}
\end{figure}

Figure~\ref{fig:supp_cond_first} presents 16-frame occupancy generation conditioned on an observed first frame and a planned trajectory (15 inter-frame actions). The initial frame is encoded by the frozen GA-ESS VAE, and its latent is repeated across the sequence as a soft condition. The model is fine-tuned for 80 epochs and jointly generates the full 16-frame sequence. The figure compares the odd-numbered generated frames with the corresponding ground-truth frames. The generated sequence approximately preserves the large-scale arrangement of water, terrain, and vegetation, while differences remain in local semantic boundaries and spatial details. This qualitative example illustrates the use of initial occupancy observations and trajectory information for conditional generation, without establishing frame-wise prediction accuracy.




\end{document}